\documentclass{article}
\usepackage{guidedock_conference,times}

\usepackage{amsmath,amsfonts,bm}

\def\eqref#1{equation~\ref{#1}}

\def\1{\bm{1}}

\DeclareMathAlphabet{\mathsfit}{\encodingdefault}{\sfdefault}{m}{sl}
\SetMathAlphabet{\mathsfit}{bold}{\encodingdefault}{\sfdefault}{bx}{n}

\usepackage{algorithm}
\usepackage{hyperref}
\usepackage{url}
\usepackage{bm}
\usepackage{mathtools}
\usepackage{amsthm}
\usepackage{amssymb}
\usepackage[capitalize]{cleveref}
\usepackage{booktabs}
\usepackage{amsfonts}
\usepackage{microtype}
\usepackage{multirow}
\usepackage[table]{xcolor}
\usepackage{subcaption}
\usepackage{nicefrac}       
\usepackage{array}
\usepackage{algpseudocode}
\usepackage{graphicx}
\usepackage{amsmath}
\usepackage{enumitem}
\usepackage{siunitx}
\usepackage{wrapfig}
\usepackage{placeins}
\Crefname{appendix}{appendix}{appendices}
\Crefname{appendix}{Appendix}{Appendices}

\definecolor{guidedock}{HTML}{E3E2F0}

\title{GuideDock: Geometry-Guided Diffusion for\\Rigid Protein-Protein Docking}

\author{\textbf{Patrick Soga, Zhenyu Lei, Yinhan He,}\\
\textbf{Camille L. Bilodeau, Jundong Li} \\
University of Virginia \\
\texttt{\{zqe3cg, vjd5zr, nee7ne, cur5wz, jl6qk\}@virginia.edu}}

\iclrfinalcopy
\begin{document}

\maketitle

\begin{abstract}
    Modeling 3D protein-protein interactions is central to structural biology and the design of drugs and therapeutics. Recent deep learning methods for rigid binder pose prediction can be more efficient than classical docking software and expensive co-folding models. However, these methods typically operate directly in $\mathrm{SE}(3)$ pose space with limited explicit priors over interface geometry. As a result, they must jointly learn which binder-receptor regions are compatible and which rigid transformations realize that compatibility, often leading to unreliable sampling and suboptimal accuracy. In this work, we introduce \textsc{GuideDock}, a framework that guides diffusion-based pose generation with distance maps recovered by latent flow matching. \textsc{GuideDock} treats recovered distance maps as soft geometric constraints that steer the diffusion process toward physically plausible rigid poses. Across DIPS-Het and Docking Benchmark 5.5, \textsc{GuideDock} outperforms competing deep learning-based rigid docking baselines, {improving mean DockQ by 30\% and reducing mean complex RMSD by 15\% on average across the two datasets, relative to the current best MSA-free neural rigid-docking baselines} while running up to 300 times faster than {AlphaFold-Multimer}.
\end{abstract}

\vspace{-2mm}
\section{Introduction}
\vspace{-2mm}
Proteins are fundamental to all life, facilitating nearly all biological processes. In particular, interactions between proteins play a crucial role in applications such as immune recognition \& response~\citep{Jardetzky1997-um} and enzyme regulation~\citep{Frieden1971-tp}. In these interactions, a binding partner engages a receptor at specific 3D interfaces to trigger a response. Predicting how a binder docks with a target receptor is therefore highly important for designing new proteins and therapeutics.

Template- and score-based docking models~\citep{Schneidman-Duhovny2005-qp,Yan2017-xm,Schindler2017-zq} can achieve high accuracy for protein-protein docking. More recently, deep learning methods in the AlphaFold and Boltz families~\citep{evans2021protein,passaro2025boltz2,wohlwend2024boltz1} have become a competitive research direction by training neural networks on large structural datasets derived from the Protein Data Bank (PDB)~\citep{wen_pepbdb_2019,berman_pdb_2000}. These co-folding models predict binder-receptor complex coordinates from scratch and can be highly accurate, but they solve a broad complex-prediction problem with substantial inference cost. They also depend on features obtained by mining terabyte-scale protein databases for multiple sequence alignments (MSAs)~\citep{Needleman1970-af,Feng1987-ge}, which adds overhead when evaluating large libraries of candidate pairs.

This work targets the complementary \textit{rigid} docking regime, where candidate binder and receptor conformations are provided and the task is to infer their relative pose. This regime is well-established in the protein-docking community, serving as a foundational stage for high-throughput virtual sampling, ranking, and refinement~\citep{janin2010docking,vakser2014protein} where running a co-folding model for every pair can be computationally prohibitive. We do not aim to replace co-folding models in unconstrained complex prediction; instead, we focus on MSA-free rigid pose inference, where throughput and sample efficiency are central requirements. Several MSA-free deep learning approaches~\citep{ganea2022independent,ketata2023diffdockpp,yu2024rigid,wu2024ebmdock} have been proposed for this regime. However, they largely operate in raw six-dimensional pose space, with three rotational degrees of freedom for $\bm R$ (pitch, yaw, and roll) and three translational degrees of freedom for $\bm t$ ($x$, $y$, and $z$). The model must therefore jointly learn which binder and receptor regions are geometrically compatible and which $(\bm R, \bm t)$ realizes that compatibility, which is difficult to solve directly, revealing a need for more explicit geometric priors to guide pose estimation.

In this work, we move beyond direct pose-space modeling by using inter-residue geometry to guide pose estimation. Rather than predicting $(\bm R, \bm t)$ directly, we first learn a generative prior over pairwise distance maps between the binder and receptor. Distance maps capture continuous interface geometry while remaining invariant to global rotations and translations, providing a mid-level representation that is richer than discrete contact patterns and more structured than full coordinates. By generating plausible distance maps, we constrain the set of viable poses to refine pose optimization. We instantiate this idea in \mbox{\textsc{GuideDock}}, a novel framework that pairs a latent flow matching model over distance maps with a rigid pose diffusion model. The latent flow matching module learns to predict distances between binder and receptor residues, yielding soft constraints on the pose space that in turn steer the pose diffusion model towards more physically plausible poses, enhancing docking performance.
In summary, our key contributions are the following:
\begin{itemize}[topsep=2pt,itemsep=8pt,parsep=0pt,partopsep=0pt]
    \item We introduce \textsc{GuideDock}, a geometry-guided diffusion framework that uses predicted distance maps as soft constraints for rigid pose generation.
    \item We show that \textsc{GuideDock} improves the accuracy-throughput tradeoff over MSA-free rigid docking baselines on DIPS-Het and Docking Benchmark 5.5 {by maintaining second-level latency and improving mean DockQ by 30\% and reducing mean complex RMSD by 15\% on average across the two datasets, relative to the best reported MSA-free neural rigid-docking baseline for each metric and dataset}.
\end{itemize}

\vspace{-2mm}
\section{Preliminaries and Related Work}
\vspace{-4mm}
\paragraph{Notation.}  All proteins are composed of chains of amino acids known as \textit{residues}. For binder and receptor proteins $B = (B_i)_{i=1}^M$ and $R = (R_i)_{i=1}^N$, we represent the 3D Cartesian coordinates of each residue by their $\alpha$-carbons, denoted by $\bm X_B \in \mathbb{R}^{M \times 3}$ and $\bm X_R \in \mathbb{R}^{N \times 3}$. The $\alpha$-carbons naturally define the overall structure of a protein, sufficient to identify sheets, helices, and other structural features~\citep{Webber2001-zq}. This notation naturally extends to include side-chain atoms and other backbone heavy atoms if desired. For a given complex, we define the inter-residue distance matrix between $B$ and $R$ as $\bm D \in \mathbb{R}_+^{M \times N}$, where $\bm D_{ij} = \lVert\bm X_{B_i} - \bm X_{R_j}\rVert_2$ is the Euclidean distance between residues $B_i$ and $R_j$. For convenience, we may use $\bm b_i$ and $\bm r_i$ in place of $\bm X_{B_i}$ and $\bm X_{R_i}$, respectively.

\paragraph{Problem Definition.} Our task is rigid protein-protein docking: given fixed binder and receptor conformations, we seek the binder placement that recovers the native complex. This formulation isolates the pose-inference component of docking by considering rigid-body rotations and translations. Concretely, given a binder with coordinates $\tilde{\bm{X}}_B$, we seek the rotation $\bm R \in \mathrm{SO}(3)$, the 3D rotation group, and translation $\bm t \in \mathbb{R}^3$ such that the transformed binder coordinates $\bm R \tilde{\bm{X}}_B + \bm t$ are correctly positioned relative to the receptor. We represent each candidate docking solution, or pose, as a pair $(\bm R, \bm t) \in \mathrm{SE}(3)$, the group of all 3D rigid-body transformations.

\paragraph{Related Work.}
Existing protein-protein docking models can be broadly categorized into classical score-based software and deep learning methods. Score-based methods such as PatchDock~\citep{schneidman-duhovny2005patchdock} and HDock~\citep{yan2017hdock} search over protein templates and candidate poses, ranking them with empirical score functions~\citep{Moal2013-np}. These searches can be computationally expensive, motivating more efficient approaches.
Co-folding models such as AlphaFold-Multimer~\citep{evans2021protein} predict complete complex coordinates from sequence-derived features and are most appropriate when accuracy is prioritized over throughput. However, they solve a different and more expensive problem than rigid pose inference: they reconstruct the full complex rather than estimating the relative pose of available binding partners, and they rely on MSA features~\citep{Johansson-Akhe2022-zd} that require substantial compute and storage. Rigid docking methods instead target the setting in which structures are assumed to not change upon docking, forming the basis of high-throughput sampling and refinement~\citep{vakser2014protein}. Regression-based models such as EquiDock~\citep{ganea2022independent} and ElilDock~\citep{yu2024rigid} directly predict binder poses, whereas DiffDock-PP~\citep{ketata2023diffdockpp}, EBMDock~\citep{wu2024ebmdock}, and DockGPT~\citep{McPartlon2023DeepLF} use generative models to sample possible poses.

\vspace{-3mm}
\section{Background}
\vspace{-2mm}
\label{sec:background}
\paragraph{Rigid Docking as Pose Inference.}
We formalize the task of rigid docking as finding the highest probability rotation $\bm R^\ast$ and translation $\bm t^\ast$ given a protein complex $C$.
Methods such as EquiDock and ElliDock solve this problem by training an $\mathrm{SE}(3)$-equivariant regression model on ground-truth $(\bm R, \bm t)$ poses, matching keypoints and interfaces to predict the correct rotation and translation. However, regression-based methods fail to capture the full landscape of potential poses. To remedy this, DiffDock-PP and EBMDock take a generative modeling approach, learning instead to sample high-probability $(\bm R, \bm t)$ pairs.
In this work, we focus on the diffusion approach to modeling poses.
In the diffusion setting, the binder protein is randomly translated and rotated about the receptor, and a neural network is trained to predict the added noise. Formally, the forward diffusion process is described by the following stochastic differential equation (SDE)~\citep{song2021scorebased}: \begin{equation}
    \mathrm d \bm x_t = \bm f(\bm x_t, t)\,\mathrm dt + g(t)\,\mathrm d \bm w
\end{equation}
where $\bm f$ is a drift term, $g$ is a scalar diffusion coefficient, and
$\bm w_t$ is standard Brownian motion. The forward process gradually corrupts samples from the data distribution, defining a family of distributions $p_t(\bm x_t)$ over time that the reverse-time process aims to invert. Training a diffusion model then amounts to learning the reverse-time SDE
\begin{equation}
    \mathrm d \bm x = [\bm f(\bm x_t, t) - g(t)\nabla_{\bm x_t}\log p_t (\bm x_t)] \mathrm dt + g(t) \mathrm d\bar{\bm w}
\end{equation}
by fitting a neural network $\bm s_\theta(\bm x_t , t)$ to the score function $\nabla_{\bm x_t}p(\bm x_t)$~\citep{song2019generative,song2021scorebased,hyvarinen2005estimation}, where $\mathrm d \bar{\bm w}$ is a standard Wiener process in reverse time. Sampling is performed by initializing a random $(\bm R_T, \bm t_T)$ and then numerically integrating the reverse-time diffusion process. More details on diffusion models and how they are defined for rigid-body motions are in~\Cref{sec:dsm,sec:diff-rotations}.

Generative models capture the multi-modal nature of docking better than regression-based methods, but they also introduce a selection problem. Rather than producing a single estimate of $(\bm R^\ast,\bm t^\ast)$, one must (1) draw plausible samples from $p(\bm R,\bm t\mid C)$ and (2) identify the best pose among them. Because these models are stochastic and only weakly constrained by geometry, they require several samples before producing an adequate pose.

\paragraph{Distance Maps for Rigid Docking.}
\textsc{GuideDock} seeks to attain the best of both worlds between generative models and geometric constraints. That is, rather than operating directly over rigid-body transformations with minimal structural constraints, we guide pose generation with pairwise distance maps that encode interface geometry. These maps act as a geometric prior by favoring diffusion trajectories whose transformations are consistent with plausible binder-receptor distances. This reduces the portion of pose space explored by the stochastic sampler and improves both sample efficiency and per-sample reliability.

In an ideal setting, an accurate distance map completely determines the binder's position relative to the receptor up to a rigid-body transformation~\citep{vassura2008recon,pietal2015gdfuzz3d}. This motivates a natural but brittle baseline: \textit{decode a pose directly from a predicted distance map}. This is straightforwardly achieved using multidimensional scaling (MDS) algorithms~\citep{Mead1992-uz,torgerson1952multidimensional}. However, direct recovery is brittle because small errors in the predicted distance map can lead to large errors in the recovered pose, and there is no guarantee that a neural network's predicted distance map $\hat{\bm{D}}$ will be a valid Euclidean distance matrix. See \Cref{appendix:bad-mds} for an explanation of how distance maps can be used to recover poses and an example of how invalid distance maps can lead to poor pose recovery.

\vspace{-2mm}
\section{Method}
\vspace{-2mm}
\label{sec:method}
These shortcomings motivate the use of inter-partner distance maps in \textsc{GuideDock} as soft guidance rather than brittle hard constraints, as in the MDS case. The goal is to bias sampling toward plausible regions of $\mathrm{SE}(3)$ while retaining the flexibility of diffusion-based pose generation.
\begin{figure}
    \centering
    \includegraphics[width=0.8\linewidth]{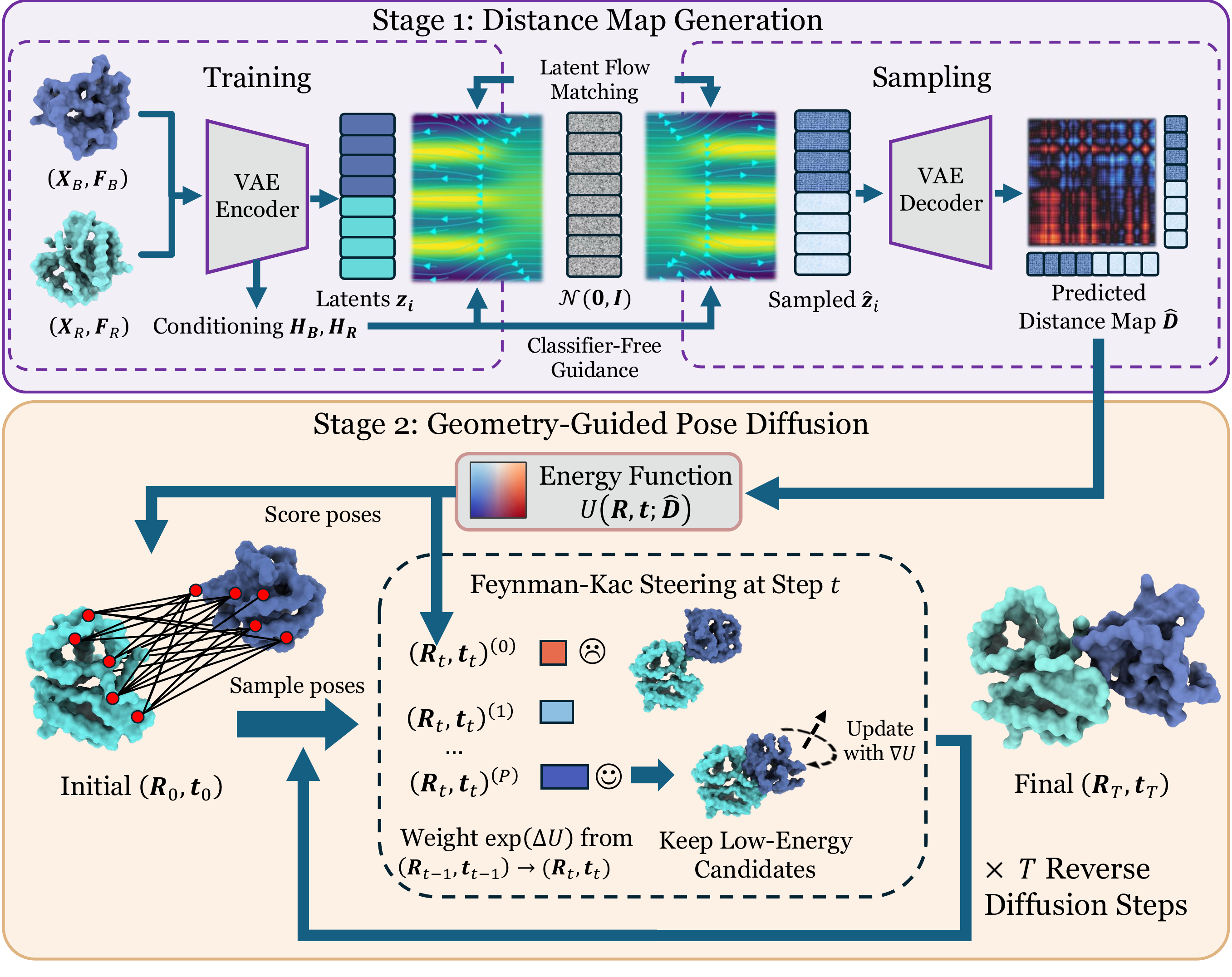}
    \caption{Pipeline for \textsc{GuideDock}. Binder and receptor structures are input into a latent flow matching model that generates a distance map $\bm D$ describing the geometry of the binding interface. This distance map is then used to guide a diffusion model over pose space via a differentiable potential $U(\bm R, \bm t; \bm D)$ that encourages sampling of poses whose induced distance maps $\bm{\mathcal D}(\bm R, \bm t)$ agree with $\bm D$.}
    \label{fig:pipeline}
    \vspace{-4mm}
\end{figure}
Concretely, \textsc{GuideDock} decomposes rigid docking into two coupled generative processes: (1) a latent flow matching prior over binder-receptor distance maps and (2) a diffusion model over pose space whose score field is guided by the predicted distance maps through a differentiable potential. This guidance biases sampling toward poses whose induced inter-residue distances agree with the generated interface geometry, without requiring hard constraint satisfaction.

\vspace{-2mm}
\subsection{Guiding Diffusion with Distance Maps}
\vspace{-2mm}
\label{sec:guidance}
Given a distance map ${\bm{{D}}}$ and a sampled rigid-body pose $(\bm R, \bm t)$, we define a potential energy function $U(\bm R, \bm t; {\bm{{D}}})$ that measures how well $(\bm R, \bm t)$ aligns binder and receptor residues $\bm b_i$ and $\bm r_j$ to match $\bm D$. For simplicity, let $\bm T = (\bm R, \bm t)$, and let $\bm {\mathcal D}(\bm T) \in \mathbb R^{M \times N}$ with entries ${\bm{\mathcal D}_{ij}(\bm T) = \lVert \bm R\bm b_i + \bm t - \bm r_j \rVert}$ be the distance map induced by $\bm T$. Our potential is defined as
\begin{equation}
    \label{eq:distU}
    U(\bm T; {\bm{{D}}}) = \frac{1}{2}\sum_{i=1}^M \sum_{j=1}^N \left(\bm {\mathcal D}_{ij}(\bm T) - {\bm D}_{ij}\right)^2.
\end{equation}
From a probabilistic perspective, this potential defines a Boltzmann likelihood over distance maps:
\begin{equation}
    p(\bm{{D}} \mid \bm T) \propto \exp\left(-U(\bm T; \bm{{D}})\right).
\end{equation}
Under this model, distance maps consistent with $\bm T$ are high probability, while inconsistent distance maps have low probability.
We now combine this likelihood with the pose prior $p_\theta(\bm T \mid C)$ from our pose diffusion model where $C$ stands for protein complex information (e.g., sequence and internal structural information). Following Bayes' rule, this leads to the posterior distribution over poses:
\begin{align}
    p(\bm T \mid C, \bm{{D}}) &\propto p_\theta(\bm T \mid C)\,p(\bm{{D}} \mid\bm T) \\
    &\propto p_\theta(\bm T \mid C) \exp(-U(\bm T; \bm D)),
\end{align}
which up-weights poses whose induced distance maps agree with $\bm D$. Directly sampling from this tilted distribution is intractable, so we approximate it with Feynman-Kac (FK) steering~\citep{singhal2025a}. FK steering is a sequential Monte Carlo (SMC) procedure that samples multiple candidate poses, called \textit{particles}, and resamples them according to a potential function. Specifically, we tilt each transition kernel of the reverse diffusion process ${p_\theta\left(\bm T_{t}\mid \bm T_{t+1}, C\right)}$ to bias the trajectory toward low-energy poses. For every particle $p \in \{1, \dots, P\}$, we define an unnormalized tilted transition density
\begin{equation}
    \label{eq:tilted}
    p_\theta\!\left(\bm T_t^{(p)} \mid \bm T_{t+1}^{(p)}, C\right)\, G_t^{(p)}
\end{equation}
where $G_t^{(p)}$ is a time-dependent weight based on the induced decrease in energy from $\bm T_{t+1}^{(p)}$ to $\bm T_t^{(p)}$ defined by
\begin{equation}
 G_t^{(p)} = \exp\!\left(U\!\left(\bm T_{t+1}^{(p)}; \bm D\right) - U\!\left(\!\bm T_t^{(p)}; \bm D\right)\right).
\end{equation}
We then resample $P$ particle indices with replacement from a multinomial distribution according to their normalized energy weights $w_t^{(p)} = \operatorname{Softmax}(\{G_t^{(p)}\}_{p=1}^P)$ via
\begin{equation}
\label{eq:fk_resample}
\big(a_t^{(1)},\ldots,a_t^{(P)}\big)\;\sim\;\mathrm{Multinomial}\!\left(P;\,{w}_t^{(1)},\ldots,{w}_t^{(P)}\right),
\end{equation}
and set $\bm T_t^{(p)}$ to $\bm T_t^{(a_t^{(p)})}$ for each $p$. At the end of the reverse process when $t=0$, we finally pick the lowest-energy $\bm T_0^{(p)}$.

In practice, following~\citet{wohlwend2024boltz1}, we add gradient-based guidance~\citep{bansal2024universal} to bias trajectories toward low-energy poses. After resampling, we rotate and translate the denoised pose $\bm T_t^{(p)}$ for each particle using gradients of $U$. See \Cref{sec:rigid-updates} for the manifold-aware update rule. To account for this guided perturbation, we adjust the importance weights for the next resampling step with the update
\begin{equation}
    \label{eq:new-weight}
    H_t^{(p)} = \frac{p_\theta\left(\bm T_t^{(p)} \mid \bm T_{t+1}^{(p)}, C\right)}{p_\theta\left(\bm T_t^{(p)} - \alpha\nabla_{(\bm R_t^{(p)}, \bm t_t^{(p)})}\, U(\bm T_t^{(p)}) \mid \bm T_{t+1}^{(p)}, C\right)} G_t^{(p)},
\end{equation}
where $\alpha$ is a scalar step size, and resample with this weight instead of only $G_t^{(p)}$ in \Cref{eq:tilted}. This steers the reverse diffusion process toward low-energy poses while approximately preserving sampling from the tilted posterior. 

\vspace{-2mm}
\subsection{From Distance Gradients to Rigid-Body Updates}
\vspace{-2mm}
\label{sec:rigid-updates}
Performing the rigid-body update requires computing translational and rotational gradients of the distance potential $U$. While automatic differentiation can be applied directly to a parameterization of $\bm R$, rotations lie on the nonlinear manifold $\mathrm{SO}(3)$, so naïve Euclidean gradient updates may fail to preserve orthogonality and can exhibit parameterization-dependent numerical behavior~\citep{geist2024rotations}.
To address this, we aggregate residue-level forces induced by $U$ and convert them into a global rigid-body update in the Lie algebra of $\mathrm{SO}(3)$, following~\citet{jin2023unsupervised}. This yields rotational updates that remain on the rotation manifold and improve numerical stability in our experiments.

Specifically, let $\bm x_i = \bm R \bm b_i + \bm t$ be the transformed binder coordinate under $(\bm R, \bm t)$. We can express the gradient contribution of binder residue $\bm b_i$ and receptor residue $\bm r_j$ as
\begin{equation}
    \bm g_{ij} = \left(\lVert \bm x_i - \bm r_j \rVert - \hat{\bm D}_{ij}\right)\frac{\bm x_i - \bm r_j}{\lVert \bm x_i - \bm r_j \rVert}.
\end{equation}
Now let $\bm g_i = \nicefrac{1}{N}\sum_{j=1}^N \bm g_{ij}$ be the average gradient acting on binder residue $i$ from all residues in the receptor.
To convert this to a rigid-body update, we first interpret each $\bm f_i = -\bm g_i$ as a force acting on the corresponding binder residue as a rigid object. Our goal then is to compute the angular velocity (rotational gradient) of the entire binder. Let $\bm \mu$ be the center of mass of the binder residues, and define the centered coordinates as $\bm \rho_i = \bm x_i - \bm \mu$. Then, the net force and torque exerted by our guidance gradient are
\begin{equation}
    \bm F = \sum_{i} \bm f_i; \quad \bm \tau = \sum_i \bm \rho_i \times \bm f_i
\end{equation}
where $\times$ denotes the vector cross product. To account how the binder residues are distributed about the center of mass, we may then define the inertia tensor
\begin{equation}
    \bm{\mathcal I} = \sum_i \left(\lVert\bm \rho_i \rVert^2 \bm I_3 - \bm \rho_i \bm \rho_i^\top\right).
\end{equation}
Following Euler's rotation equation~\citep{truesdell1977first}, the angular acceleration $\frac{d\bm \omega}{dt}$ can then be found using
\begin{equation}
    \frac{d\bm\omega}{dt}= (\bm{\mathcal I} + \alpha\bm I_3)^{-1}\bm \tau
\end{equation}
where $\alpha < 0.001$ is a small stabilizing constant. We then take an Euler step to estimate the angular velocity (rotational gradient) as
\begin{equation}
    \label{eq:rot-grad}
    \nabla_{\bm R}\, U(\bm R, \bm t; \bm D) = (\bm{\mathcal I} + \alpha\bm I_3)^{-1}\bm \tau\Delta t \approx \bm\omega_{\Delta t}
\end{equation}
for a small step size $\Delta t$, assuming the initial angular velocity $\bm\omega_0$ is 0~\citep{jin2023unsupervised,huang2024redock}.
On the other hand, we may straightforwardly derive the translational gradient as simply the average force applied to each of the binder's residues:
\begin{equation}
    \label{eq:t-grad}
    \nabla_{\bm t}\, U(\bm R, \bm t; \bm D) = \frac{1}{M}\sum_{i=1}^M \bm f_i.
\end{equation}
These equations make computing the guidance gradient both more stable and principled, avoiding any particular rotation parameterization. Using \Cref{eq:t-grad,eq:rot-grad}, we steer the pose diffusion model's reverse trajectory after resampling and updating the importance weight~\Cref{eq:new-weight}.

{Because predicted interchain distances are coupled by protein geometry, we use MDS to reconstruct them jointly with the supplied intrachain distances. Let $\tilde{\bm D}^{\mathrm{MDS}}_{ij}$ denote the reconstructed distance between binder residue $i$ and receptor residue $j$~\citep{Mead1992-uz}; see \Cref{appendix:bad-mds} for MDS details. We use the reconstruction to reweight the contribution of each residue pair to the rigid-body update:}
  \begin{equation}
      u_{ij}=1-\hat{\bm D}_{ij}^{-1}
      \left|\hat{\bm D}_{ij}-\tilde{\bm D}^{\mathrm{MDS}}_{ij}\right|.
  \end{equation}
{This weight as a geometric heuristic incorporating information from the full distance map into the balance of forces and torques guiding the pose.}

\vspace{-2mm}
\subsection{Architecture}
\vspace{-2mm}
\label{sec:architecture}
We now provide an overview of the \textsc{GuideDock} architecture. Binder and receptor features are passed to a latent flow matching model~\citep{rombach2022high,dao2023flow} that predicts a distance map $\bm D$ used for steering through the equations in \Cref{sec:guidance,sec:rigid-updates}. Candidate poses are generated by a pose diffusion model trained with a denoising score matching objective. We opt for a generative prior over $\bm D$ to enable sampling multiple distance maps.

\paragraph{Input Representation.} In all components of \textsc{GuideDock}, we initialize residue features with 1280-dimensional embeddings from E1-600M~\citep{jain2025e1} before projecting them to the model dimension $d$. We use E1 rather than models such as ESM-2~\citep{lin2022language} because E1 uses retrieved homologous sequences during pre-training, which strengthens evolutionary signals relevant to distance prediction. This provides some benefits of MSAs without their inference-time cost. See \Cref{appendix:plm-sensitivity} for studies comparing E1-600M with ESM-2-650M.

\paragraph{Pose Diffusion Model.} The backbone pose diffusion model contains geometry-aware multi-head cross-attention layers followed by successive custom FrameFlow layers~\citep{yim2023fast,yim2024improved} from FlashIPA~\citep{liu2025flash}, chosen for their $\mathrm{SE}(3)$-equivariance and speed compared to tensor product-based networks~\citep{thomas2018tensorfieldnetworksrotation}. Let $\bm F_B \in \mathbb{R}^{M \times d}$ and $\bm F_R \in \mathbb{R}^{N \times d}$ be the initial binder and receptor sequence embeddings. We first use a cross-attention mechanism to mix their features using their inter-residue distances in a learnable attention bias mechanism. See \Cref{appendix:pose-diffusion} for details. The resulting embeddings $\bm F'_B$ and $\bm F'_R$ are then concatenated along the sequence dimension to form the complex residue embeddings $\bm F_C \in \mathbb{R}^{(M+N) \times d}$, which are then processed with
\begin{equation}
    \bm H_C = \operatorname{GeomLayer}\left(\bm F'_{C}, \bm X_{C}, \bm P_t\right) + \bm F'_{C}
\end{equation}
where $\bm P_t$ stands for the noise embedding of time step $t$, and $\operatorname{GeomLayer}$ stands for FrameFlow-style geometric layers detailed in~\Cref{appendix:geomlayer}. $\bm H_C$ is then fed to a shallow transformer~\citep{vaswani2017attention} and then passed through separate gated residual MLP heads to predict the translational and rotational scores. Additional architectural and training details are provided in~\Cref{appendix:pose-diffusion}.

\paragraph{Distance Map VAE.} The distance map generative model relies on a variational autoencoder (VAE)~\citep{kingma2014auto} to decode denoised embeddings into distance maps. Similar to the pose diffusion model, the VAE encoder consists of FrameFlow-style layers followed by a transformer with intra-chain distance embeddings as attention biases. Let $\bm F_C \in \mathbb{R}^{(M+N) \times d}$ denote the concatenated binder and receptor features. The encoder outputs embeddings
\begin{equation}
    \bm Z_C^\mathrm{enc} = \operatorname{Transformer}(\operatorname{GeomLayer}(\bm F_C)).
\end{equation}
Then, the mean and variance of the Gaussian distribution over the residue latents are computed with
\begin{equation}
    \bm \mu_C, \log \bm \sigma_C = \operatorname{Linear}(\operatorname{LayerNorm}(\bm Z_C^\mathrm{enc}))
\end{equation}
from which we sample latent tokens $\bm Z_C = \bm \mu_C + \sigma_C \odot \bm \epsilon$ where $\bm \epsilon \sim \mathcal N(0, \bm I)$. During decoding, each latent token is processed by a stack of transformer layers in the model dimension $d$. Pairwise distances are then predicted using a two-layer MLP from the up-projected latent embeddings. The VAE is trained with MSE loss on ground-truth distance with an added cross-entropy loss for predicting amino acid sequence identities to preserve chemical information. See \Cref{appendix:vae} for details.

\paragraph{Distance Map Latent Flow Matching Model.} For the latent flow matching model, sampled latents $\bm Z$ are projected up to the model dimension $d$ with a linear layer and passed to a transformer using intra-chain distances as attention biases, similar to the VAE, resulting in embeddings $\bm Z_C'$. Treating $\bm Z_C'$  as a ``clean'' sample $\bm Z_1$, we sample a random ``noisy'' latent $\bm Z_0 \sim \mathcal N(0, \bm I)$ and a time step $t \sim \mathcal U(0, 1)$ and then construct an interpolated latent via
\begin{equation}
    \bm Z_t = t \bm Z_0 + (1-t)\bm Z_1.
\end{equation}
During training, we predict the final clean latent with a DiT-based~\citep{Peebles2022DiT} denoiser network $g_\phi$ via $\bm {\hat{Z}}_1 = \operatorname{Linear}(g_\phi(\bm Z_t, t, \bm F_C))$ and draw samples by integrating the corresponding vector field $u_t(\bm Z_t \mid \hat{\bm Z}_1)$.
We opt for a flow matching model because it offers better sampling efficiency than DDPM and score-matching alternatives~\citep{song2019generative,ho2020denoising}. To recover distance maps, we use classifier-free guidance~\citep{ho2021classifierfree} to condition the flow matching model with the single-chain protein features from the VAE encoder trunk. See \Cref{appendix:flow-matching} for additional details.

\vspace{-3mm}
\section{Experiments}
\vspace{-2mm}
\paragraph{Datasets.} We evaluate \textsc{GuideDock} on two datasets: the Database of Interacting Protein Structures (DIPS)~\citep{townshend2019end} and Docking Benchmark 5.5 (DB5.5)~\citep{vreven2015updates}. DIPS is a large dataset of protein complexes sourced from the PDB, whereas DB5.5 is an expert-curated benchmark with known high-difficulty examples. We use the DIPS-Het~\citep{wang2023learning} subset of DIPS to evaluate heterogeneous, non-homomeric complexes, including antibody-antigen and enzyme-inhibitor interactions. {The original dataset description lists 9,093 training, 1,146 validation, and 1,153 test examples. The recovered evaluation archive contains 206 usable chain-pair examples from 90 PDB structures. The corresponding current selection was formed by matching the PDB identifiers listed by EBMDock to the DIPS-Het test list, yielding 216 chain-pair examples before filtering for usable inputs, yielding the 206 recovered chain-pair identifiers in \Cref{appendix:recovered-dips-ids}.} For DB5.5, we use the 25-example test split from~\citet{ganea2022independent}.

\paragraph{Training and Inference Details.} All components of \textsc{GuideDock} are trained and validated exclusively on the DIPS-Het training and validation sets, respectively, to prevent leakage. We validate the backbone pose diffusion model on a fixed set of 30 randomly selected proteins from the DIPS-Het validation set and use the highest-DockQ checkpoint in our experiments. The VAE and latent flow matching models are trained separately and validated on the same data, using distance map MSE as the monitoring metric. During inference, we use 50 denoising steps for the pose diffusion model and 100 steps for the latent flow matching model, sampling one distance map per complex and using 4 particles for FK steering. See \Cref{appendix:sensitivity-studies} for performance when averaging multiple distance maps. All training was performed on a single 80GB NVIDIA A100 GPU. For a fair comparison with the inference-time study from~\citet{wu2024ebmdock}, we report mean inference time using an RTX 3090 GPU and 12 CPU cores from an AMD EPYC CPU on a SLURM cluster.

\paragraph{Metrics.} We evaluate docking poses using the complex and interface root-mean-square deviation (RMSD), which are continuous coordinate-based metrics measuring faithfulness to the native complex/interface. We also report DockQ~\citep{basu2016dockq}, which is an overall quality metric for evaluating poses based on both RMSD and recovered contacts. See \Cref{appendix:metrics} for details. We report the mean, median, and standard deviation of each metric.

\paragraph{Baselines.} We group baselines by evaluation regime. PatchDock~\citep{schneidman-duhovny2005patchdock} and HDock~\citep{yan2017hdock} are classical score-based references, AlphaFold-Multimer~\citep{evans2021protein}, Boltz-1x~\citep{wohlwend2024boltz1}, and Chai-1~\citep{Chai-1-Technical-Report} are included as high-cost co-folding references, and EquiDock~\citep{ganea2022independent}, DiffDock-PP~\citep{ketata2023diffdockpp}, ElliDock~\citep{yu2024rigid}, and EBMDock~\citep{wu2024ebmdock} are the primary MSA-free rigid docking comparisons. This grouping reflects that co-folding models reconstruct complexes from sequence-derived features rather than solving the same fixed-conformation pose-inference problem. Whenever possible, we use the performance of each method as reported in its original paper or in papers where the method was benchmarked by other authors. We note that AlphaFold-Multimer was trained on proteins submitted to the PDB up to September 30, 2021~\citep{AlphaFold2021}, so its performance may be optimistic given that DIPS and DB5.5 contain proteins released prior to this date, resulting in potential leakage. Parentheses $(\cdot)$ in tables indicate the number of samples drawn, from which a single pose is chosen according to each method's selection strategy. For EBMDock, this refers to the lowest-energy pose; for DiffDock-PP, this refers to the pose with the highest score from the authors' pre-trained confidence model. {For GuideDock, we use 1 final candidate pose reached via 4 FK particles.}

\vspace{-2mm}
\subsection{DIPS-Het and DB5.5 Results}
\vspace{-2mm}
\begin{table}
\caption{Rigid docking results on DIPS-Het. Arrows indicate whether higher/lower is better.}
\label{tab:dips-het}
\centering
\setlength{\tabcolsep}{4pt}
\resizebox{\textwidth}{!}{
    \begin{tabular}{llcccccccccc}
    \toprule
    & & \multicolumn{3}{c}{\textbf{Complex RMSD} $\bm \downarrow$}
    & \multicolumn{3}{c}{\textbf{Interface RMSD} $\bm \downarrow$}
    & \multicolumn{3}{c}{\textbf{DockQ} $\bm \uparrow$}
    & {\textbf{Time (s)} $\bm \downarrow$} \\
    \cmidrule(lr){3-5} \cmidrule(lr){6-8} \cmidrule(lr){9-11} \cmidrule(lr){12-12}
    \textbf{Category} & \textbf{Method}
    & Mean & Median & Std
    & Mean & Median & Std
    & Mean & Median & Std & Mean \\
    \midrule
    \multirow{2}{*}{Score-based}
    & PatchDock              & 19.34 & 17.95 & 10.30 & 17.16 & 16.17 & 10.35 & 0.04 & 0.02 & 0.20 & 2232 \\
    & HDock                  &  2.04 &  0.23 &  5.98 &  2.67 &  0.25 &  8.51 & 0.88 & 0.98 & 0.28 & 782\\
    \midrule

    \multirow{3}{*}{Co-folding}
    & AlphaFold-Multimer     &  6.45 &  4.66 &  8.17 &  6.14 &  2.12 &  8.43 & 0.48 & 0.52 & 0.31 & 1940\\
    & Boltz-1x               &  9.62 &  4.96 & 10.26 &  6.47 &  2.63 &  8.01 & 0.35 & 0.33 & 0.22 & 120.5\\
    & Chai-1                 &  7.79 &  3.96 &  8.51 &  5.64 &  1.77 & 7.45 & 0.38 & 0.39 & 0.22 & 168.6\\
    \midrule
    \multirow{5}{*}{MSA-free rigid}
    & \textsc{EquiDock}               & 11.73 & 10.94 &  7.19 & 11.43 & 10.82 &  6.60 & 0.12 & 0.05 & 0.18 & 3.9 \\
    & \textsc{DiffDock-PP} (5)        & 12.09 & 11.87 &  9.88 & 13.79 & 12.50 & 11.72 & 0.24 & 0.04 & 0.35 & 30.9\\
    & \textsc{ElliDock}        & 13.64 & 13.33 & 7.03 & 15.50 & 13.80 & 7.05 & 0.06 & 0.03 & 0.08 & 1.9  \\
    & \textsc{EBMDock} (5)            &  9.09 &  7.95 &  6.83 &  8.98 &  6.93 &  6.20 & 0.22 & 0.12 & 0.22 & 8.3 \\
    \rowcolor{guidedock}
    & \textsc{GuideDock} (1)      & 8.17 & 5.94 & 7.29 & 8.95 & 6.68 & 7.71 & 0.27 & 0.16 & 0.28 & 7.5 \\
    \bottomrule
    \end{tabular}
    \vspace{-6mm}
}
\end{table}
\begin{table}
\caption{Rigid docking results on DB5.5.}
\label{tab:db5.5}
\centering
\setlength{\tabcolsep}{4pt}
\resizebox{\textwidth}{!}{
    \begin{tabular}{llcccccccccc}
    \toprule
    & & \multicolumn{3}{c}{\textbf{Complex RMSD} $\bm \downarrow$}
    & \multicolumn{3}{c}{\textbf{Interface RMSD} $\bm \downarrow$}
    & \multicolumn{3}{c}{\textbf{DockQ} $\bm \uparrow$}
    & {\textbf{Time (s)} $\bm \downarrow$} \\
    \cmidrule(lr){3-5} \cmidrule(lr){6-8} \cmidrule(lr){9-11} \cmidrule(lr){12-12}
    \textbf{Category} & \textbf{Method}
    & Mean & Median & Std
    & Mean & Median & Std
    & Mean & Median & Std & Mean \\
    \midrule
    \multirow{2}{*}{Score-based}
    & PatchDock              & 16.46 & 16.52 &  7.56 & 15.60 & 15.29 &  6.03 & 0.05 & 0.02 & 0.01 & 951 \\
    & HDock                  &  5.55 &  0.42 &  9.42 &  5.19 &  0.31 &  8.99 & 0.72 & 0.97 & 0.42 & 703 \\
    \midrule

    \multirow{3}{*}{Co-folding}
    & AlphaFold-Multimer     &  7.65 &  4.86 &  8.03 &  6.41 &  1.69 &  7.66 & 0.48 & 0.55 & 0.10 & 2540 \\
    & Boltz-1x               &  6.23 &  2.77 &  5.56 &  4.50 &  1.10 &  5.52 & 0.38 & 0.52 & 0.25 & 128.9 \\
    & Chai-1                 &  6.01 &  2.88 &  6.66 &  4.48 &  1.14 &  6.19 & 0.39 & 0.49 & 0.25 & 203.4 \\
    \midrule
    \multirow{5}{*}{MSA-free rigid}
    & \textsc{EquiDock}               & 14.73 & 14.14 & 5.31 & 13.23 & 11.97 & 4.93 & 0.04 & 0.04 & 0.03 & 3.8 \\
    & \textsc{DiffDock-PP} (5)        & 15.42 &  14.11 & 8.16 & 16.88 & 15.06 & 11.40 & 0.04 & 0.03 & 0.03 & 37.3 \\
    & \textsc{ElliDock}        & 14.41 & 13.00 & 6.78 & 12.48 & 11.13 & 4.97 & 0.06 & 0.04 & 0.06 & 1.5 \\
    & \textsc{EBMDock} (5)            & 14.77 & 15.31 & 5.11 & 14.27 & 12.93 & 5.94 & 0.06 & 0.03 & 0.06 & 7.8 \\
    \rowcolor{guidedock}
    & \textsc{GuideDock} (1)     & 11.46 & 11.52 & 4.98 & 11.40 & 10.74 & 5.15 & 0.09 & 0.05 & 0.10 & 7.4 \\
    \bottomrule
    \end{tabular}
}
\vspace{-5mm}
\end{table}
{Following~\citet{wu2024ebmdock}, we report \textsc{GuideDock} results on DIPS-Het and DB5.5.} Results are shown in \Cref{tab:dips-het} and \Cref{tab:db5.5}. Our primary comparison class is MSA-free rigid docking models that infer poses under low per-complex inference costs. {Within this class, \textsc{GuideDock} improves mean DockQ by 30\% and reduces mean CRMSD by 15\% on average across the two datasets, relative to the best reported baseline.} It achieves nearly twice the mean DockQ of DiffDock-PP on DB5.5.

We include co-folding models as high-cost references rather than direct competitors, since they solve the broader full-complex prediction problem using large-scale training (e.g. over \num{270000} examples for Boltz-1x~\citep{wohlwend2024boltz1} vs \num{9093} for \textsc{GuideDock}) and MSA-derived features. \textsc{GuideDock} targets the complementary high-throughput setting where candidate structures are already available and fast MSA-free pose inference is required.

\begin{figure}[t]
\centering
    \begin{subfigure}[t]{0.48\linewidth}
        \centering
        \includegraphics[width=\linewidth]{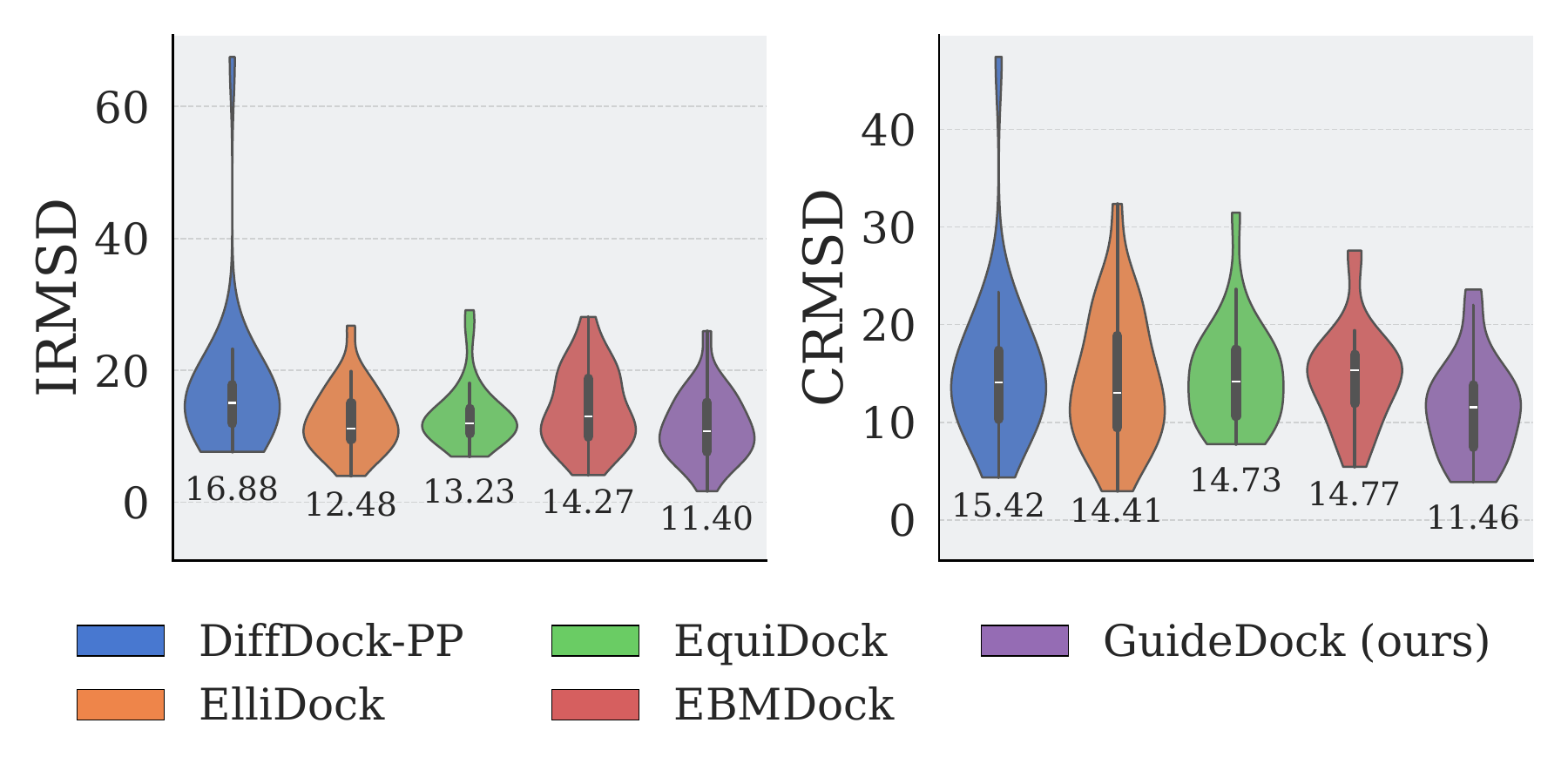}
        \caption{CRMSD and IRMSD on DB5.5. Means of the RMSD distributions are shown concurrently.}
        \label{fig:violin}
    \end{subfigure}\hfill
    \begin{subfigure}[t]{0.48\linewidth}
        \centering
        \includegraphics[width=0.95\linewidth]{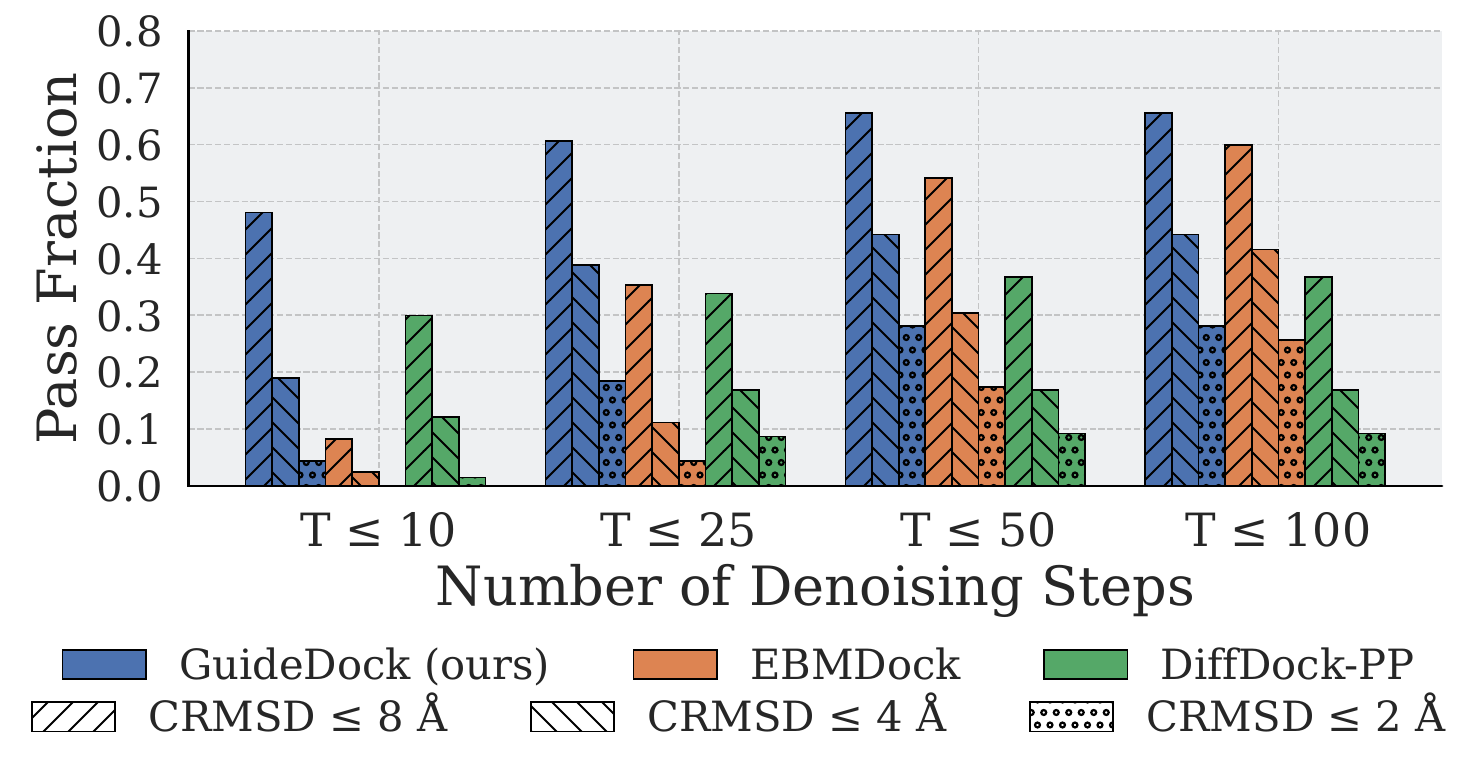}
        \caption{Fraction of samples satisfying CRMSD thresholds over denoising step cutoffs $T$ on DIPS-Het.}
        \vspace{-3mm}
        \label{fig:time-to-metric}
    \end{subfigure}
    \caption{{(a) CRMSD and IRMSD distributions on DB5.5, with means marked. (b) Fraction of DIPS-Het samples meeting the indicated CRMSD thresholds at each denoising-step cutoff.}}
    \vspace{-4mm}
\end{figure}

DB5.5 remains a particularly difficult for MSA-free deep docking methods, with low absolute DockQ across the class. Nevertheless, \textsc{GuideDock} consistently improves CRMSD and IRMSD, showing that geometry guidance moves predictions closer to the native pose even when high-DockQ complexes remain challenging. This pattern is further shown in \Cref{fig:violin}, where \textsc{GuideDock} has noticeably lower RMSD variability than DiffDock-PP, EquiDock, ElliDock, and EBMDock on DB5.5. Qualitative examples are provided in \Cref{appendix:examples}.

Runtime clarifies our specific high-throughput regime further. \textsc{GuideDock} runs {259x faster on DIPS-Het and 343x faster on DB5.5, and} up to 20x faster than Boltz-1x and Chai-1, and over 100x faster than HDock. While regression-based methods such as EquiDock and ElliDock remain expectedly faster, \textsc{GuideDock} outperforms them across all metrics while maintaining the same order of magnitude of speed. We include an efficiency study using \textsc{GuideDock}as a screening step before HDOCK in \Cref{appendix:efficiency-study}. \textsc{GuideDock} also improves time-to-performance among generative rigid docking methods by requiring only one {final candidate} pose instead of 5 or more to obtain superior results. Compared with EBMDock, it also requires fewer denoising steps (50 versus 100) and does not compute gradients of a neural potential during sampling. As shown in \Cref{fig:time-to-metric}, \textsc{GuideDock} reaches higher pass rates across CRMSD thresholds and denoising-step cutoffs than the other generative models. These results indicate that distance-map guidance helps the backbone diffusion model search a smaller and more accurate region of pose space. 
\begin{figure}
    \centering
    \includegraphics[width=0.65\linewidth]{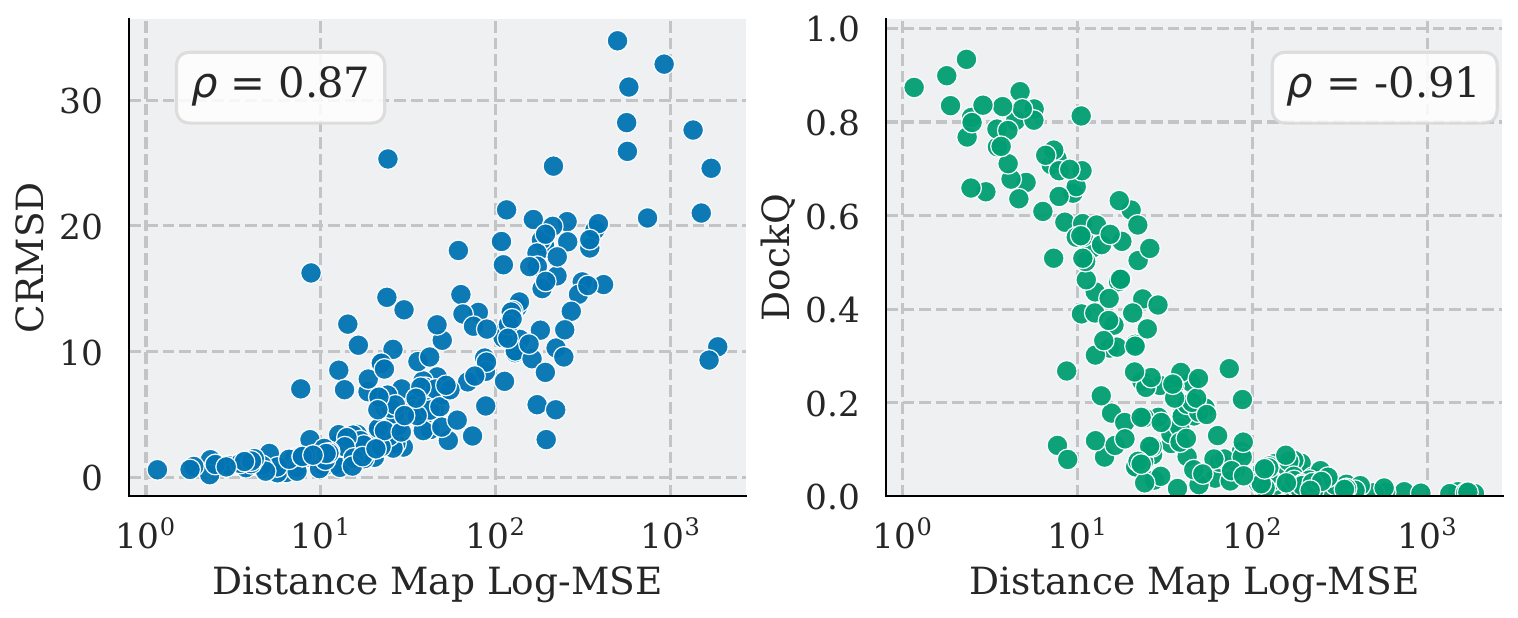}
    \caption{Metrics versus the predicted distance map's log-MSE.}
    \label{fig:distance-map-accuracy}
\end{figure}

\vspace{-2mm}
\subsection{Sensitivity to Distance Map Accuracy}
\vspace{-2mm}
In this section, we analyze how the performance of \textsc{GuideDock} depends on the accuracy of predicted distance maps. Effective geometric guidance should perform best when the predicted distance map is accurate. To test this, we compute correlations between distance map log-MSE and CRMSD, IRMSD, and DockQ on the DIPS-Het test set. \Cref{fig:distance-map-accuracy} shows a strong relationship between each docking metric and distance map log-MSE, measured by Spearman's $\rho$. As MSE decreases, each metric improves substantially, indicating that the predicted distance maps provide useful steering information for pose generation. See \Cref{appendix:sensitivity-studies} for additional sensitivity analyses on the number of sampled distance maps and the number of particles for FK steering. See also \Cref{appendix:ablation-studies} for ablations on the effectiveness of the generative guidance mechanism.

\vspace{-4mm}
\section{Conclusion}
\vspace{-3mm}
In this work, we introduced \textsc{GuideDock}, a geometry-guided diffusion model for MSA-free rigid protein-protein pose inference. By using predicted distance maps as soft constraints, \textsc{GuideDock} improves RMSD and DockQ metrics over MSA-free deep learning baselines while requiring substantially less computation than classical docking software and large co-folding models. Within the MSA-free rigid-docking regime, \textsc{GuideDock} exhibits new state-of-the-art performance, paving the way for more effective high-throughput tools for engineering protein-protein interactions. Future work includes extending this approach to flexible docking, exploring biomolecular interactions beyond proteins, and integrating evolutionary information beyond residue distances without explicit MSAs.

\subsection*{AI use statement}
LLMs (GPT-5.5 Pro) were used to review and refine the phrasing and presentation of this manuscript.
LLM-based coding agents (GPT-5.5) were also used to audit and implement basic features of the method
and all figure generation code, all of which was verified for correctness by the primary author.
All other components of the research process, e.g. ideation, formulation, arguments, and experimental setups
are human-made. We take responsibility for the final content of this work, including all text and artifacts
produced with the aid of generative AI.

\subsection*{Reproducibility statement}
See~\Cref{appendix:architecture} for full details regarding the model implementation including
the Flash Attention-based IPA modules used, training algorithms, and hyperparameters.
Regarding data, we derive our preprocessing and splitting pipelines from EBMDock~\citep{wu2024ebmdock},
whose code can be found at \url{https://github.com/wuhuaijin/EBMDock}.

\bibliography{bibliography}
\bibliographystyle{guidedock_conference}

\appendix
\section{Multidimensional Scaling}
\label[appendix]{appendix:bad-mds}
\begin{figure}[H]
    \centering
    \includegraphics[width=0.8\linewidth]{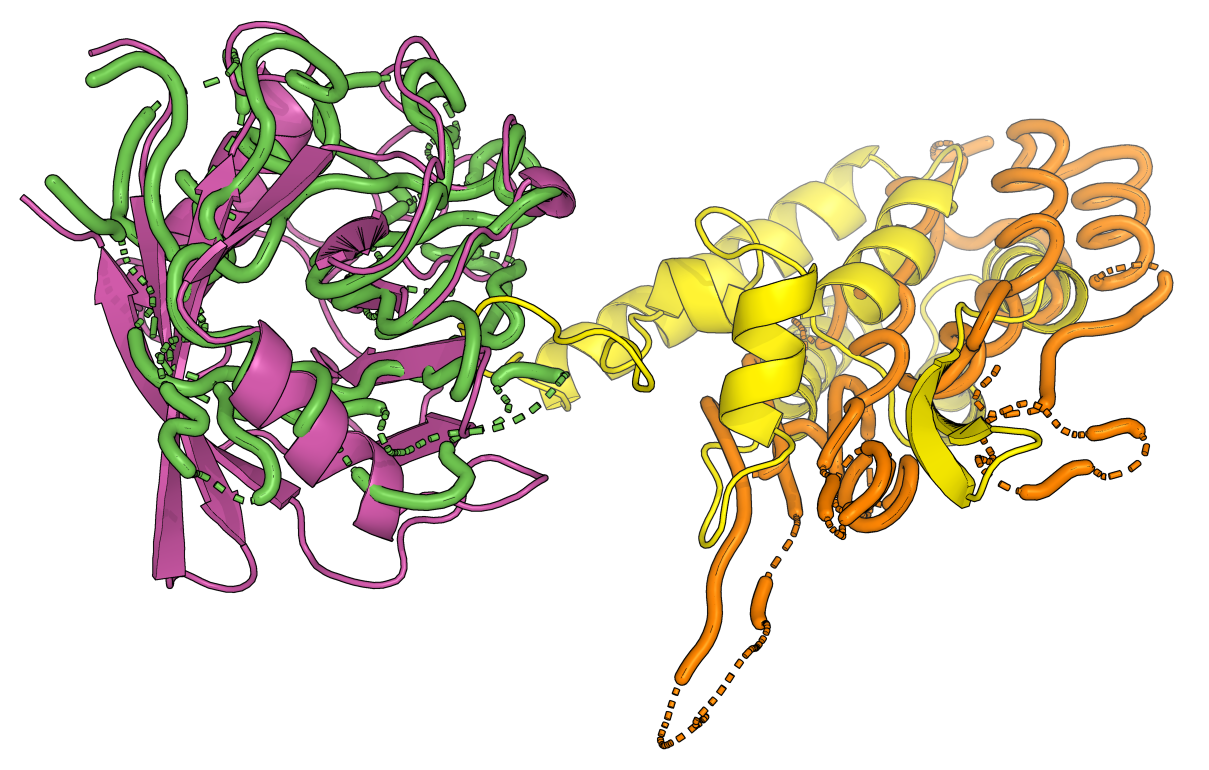}
    \vspace{-2mm}
    \caption{Example of collapse of MDS when $\bm{\hat{D}}$ is ill-conditioned. \textcolor[HTML]{a9317e}{Magenta} and \textcolor[HTML]{e6d300}{yellow} structures are ground-truth. Small perturbations in distances can result in incorrect internal geometries (\textcolor[HTML]{49ca42}{green}) and structures nearly collapsing into a plane (\textcolor[HTML]{ff7400}{orange}).}
    \vspace{-2mm}
    \label{fig:bad-mds}
\end{figure}
Finding the coordinates that satisfy a distance map is known as the multidimensional scaling (MDS) problem~\citep{Mead1992-uz,torgerson1952multidimensional}.

The first step in classical MDS is to double-center the squared Euclidean distances $\bm D^2 \in \mathbb{R}^{n \times n}$:
\begin{equation}
    \bm B = -\frac{1}{2}\bm J \bm D^2 \bm J; \quad\bm J = \bm I - \frac{1}{n}\bm 1 \bm 1^\top.
\end{equation}
$\bm B$ can then be rewritten as the gram matrix $\bm B = \bm X^\top \bm X$ where $\bm X$ contains the original 3D coordinates of the complex up to a rigid transformation. $\bm X$ is then recovered by
\begin{equation}
    \bm X = \bm V_{:3} \bm \Lambda_{:3}^{\frac{1}{2}}
\end{equation}
where $\bm V_{:3}$ contains the top-3 eigenvectors of $\bm B$ sorted by its top-3 eigenvalues $\bm \Lambda_{:3}$. Finally, the Kabsch algorithm~\citep{kabsch1976a} can be used to recover the $(\bm R, \bm t)$ needed to align a non-docked structure to $\bm X$, recovering the native complex. However, in the rigid docking case, while the intra-binder and intra-receptor residue distances are known, the binder-receptor distances are not, and directly using a neural network's predicted distances $\hat{\bm{D}}$ can only approximate a true Euclidean embedding, introducing small drifts that may lead to unusable structures. See \Cref{appendix:bad-mds} for an example. Thus, it is usually infeasible to directly use $\hat{\bm{D}}$ in an MDS pipeline for rigid docking.

\section{Denoising Score Matching Models}
\label{sec:dsm}
Denoising score matching models (DSMs)~\citep{pascal2011connection,song2019generative,song2021scorebased} are diffusion-based generative models that are trained to predict the gradient of the log-density of the data, known as the \textit{score function}, at progressing noise levels. In the DSM framework, clean samples $\bm x_0 \sim p_\text{data}$ are corrupted through a forward process described by the stochastic differential equation (SDE)
\begin{equation}
    \mathrm d \bm x_t = \bm f(\bm x_t, t)\,\mathrm dt + g(t)\,\mathrm d \bm w
\end{equation}
where $\bm f$ is a drift term, $g$ is a scalar diffusion coefficient, and
$\bm w_t$ is standard Brownian motion. Let $p_t$ denote the marginal density
of $\bm x_t$ at time $t$. In DSMs, a time-conditioned neural network
$\bm s_\theta(\bm x_t, t)$ is trained to approximate the score function $\nabla_{\bm x_t} \log p_t(\bm x_t)$
by minimizing the loss
\begin{equation}
    \mathcal L_{\text{DSM}} = \mathbb E_{\bm x_0}\mathbb{E}_{\bm x_t |\bm x_0}\left[\bm \left|\left| \bm s_\theta(\bm x_t, t) - \nabla_{\bm x_t} \log p_t(\bm x_t \mid \bm x_0) \right|\right|^2\right]
\end{equation}
where $t \sim \operatorname{Uniform}(0, 1)$. Samples are then drawn by solving the reverse SDE
\begin{equation}
    \mathrm d \bm x = [\bm f(\bm x_t, t) - g(t)\bm s_\theta(\bm x_t , t)] \mathrm dt + g(t) \mathrm d\bar{\bm w}
\end{equation}
where $\mathrm d \bar{\bm w}$ is a standard Wiener process in reverse time. In practice, these models are trained by discretizing time from 0 to 1 into $T$ steps and using closed-form perturbation kernels to approximate the forward process. For example, the forward process may be defined by $\bm x_t = \bm x_0 + \sigma_t \bm \epsilon$ where $\sigma_t$ is the noise level at time $t$, and $\bm \epsilon \sim \mathcal N(0, \bm I)$. This permits a closed form for the score function,
\begin{equation}
    \nabla_{\bm x_t}\log p_t(\bm x_t \mid \bm x_0) = -\frac{1}{\sigma_t^2}(\bm x_t - \bm x_0),
\end{equation}
which we train $\bm s_\theta$ to predict. Sampling is then approximated numerically by starting from a random $\bm x_T \sim \mathcal N(0, \sigma_T^2 \bm I)$ and iteratively taking Euler-Maruyama steps from $t = T$ to 0 via the update rule
\begin{equation}
    \bm x_{t-1} = \bm x_t + g(t)^2 \bm s_\theta(\bm x_t, t)\Delta t + g(t)\sqrt{\Delta t}\,\bm \epsilon
\end{equation}

where $\Delta t$ is a fixed step size~\citep{kloeden2010stochastic}. We use this type of model as the backbone pose generator for \textsc{GuideDock}.

\section{Diffusion Over Translations and Rotations}
\label[appendix]{sec:diff-rotations}

Formally, a diffusion process over translations can be defined by
\begin{equation}
    \bm t_t = \bm t_0 + \sigma_t \bm \epsilon, \; \bm \epsilon \sim \mathcal N(0, \bm I)
\end{equation}
for steps $1 \leq t \leq T$ where $\bm t_0 \in \mathbb R^3$ is the center of mass of the clean binder protein, and $\sigma_t$ is the variance of the noise added at step $t$.

While defining a diffusion process over translations $\bm t$ is straightforward with a Gaussian prior in $\mathbb R^3$, sampling rotations $\bm R \in \mathrm{SO(3)}$ requires additional care~\citep{bortoli2022riemannian}. In Euclidean diffusion, noise is sampled from a standard Gaussian with variance $\sigma_t^2$; for rotations, noise is sampled from $\mathrm{IGSO(3)}$~\citep{nikolayev1997normal,leach2022denoising}, whose density is defined by
\begin{equation}
    p(\omega, \sigma_t) = \frac{1-\cos \omega}{\pi}f_{\sigma_t}(\omega)
\end{equation}
where
\begin{equation}
\label{eq:heat-kernel}
    f_{\sigma_t}(\omega) = \sum_{l=0}^\infty (2l+1)\exp\left(-l(l+1)\sigma_t^2/2\right)\frac{\sin ((l+1/2)\omega)}{\sin(\omega/2)}
\end{equation}
for $\omega \in[0, \pi)$. By sampling a unit axis-angle rotation vector $\hat {\bm \omega}$ and a random angle $\omega$, the score function we train a neural network to learn is now \begin{equation}
    \nabla\log p_t(\bm R_t \mid \bm R) = \left(\frac{d}{d\omega}\log f(\omega)\right)\hat{\bm \omega}
\end{equation} where $\bm R_t = \left(\omega \hat{\bm \omega}\right)\bm R$~\citep{yim2023se3,corso2023diffdock,ketata2023diffdockpp}. In practice, following~\citet{ketata2023diffdockpp} and~\citet{leach2022denoising}, we compute a truncated expansion of \Cref{eq:heat-kernel} and then use inverse CDF sampling to sample a random rotation angle $\omega$. The axis-angle vector $\hat{\bm \omega}$ is computed by $\hat{\bm \omega} = \frac{\bm x}{||\bm x||}$ where $\bm x \sim \mathcal N(0, \bm I)$.

\section{Drawbacks of Direct Pose Diffusion}
\begin{figure}
    \centering
    \includegraphics[width=0.6\linewidth]{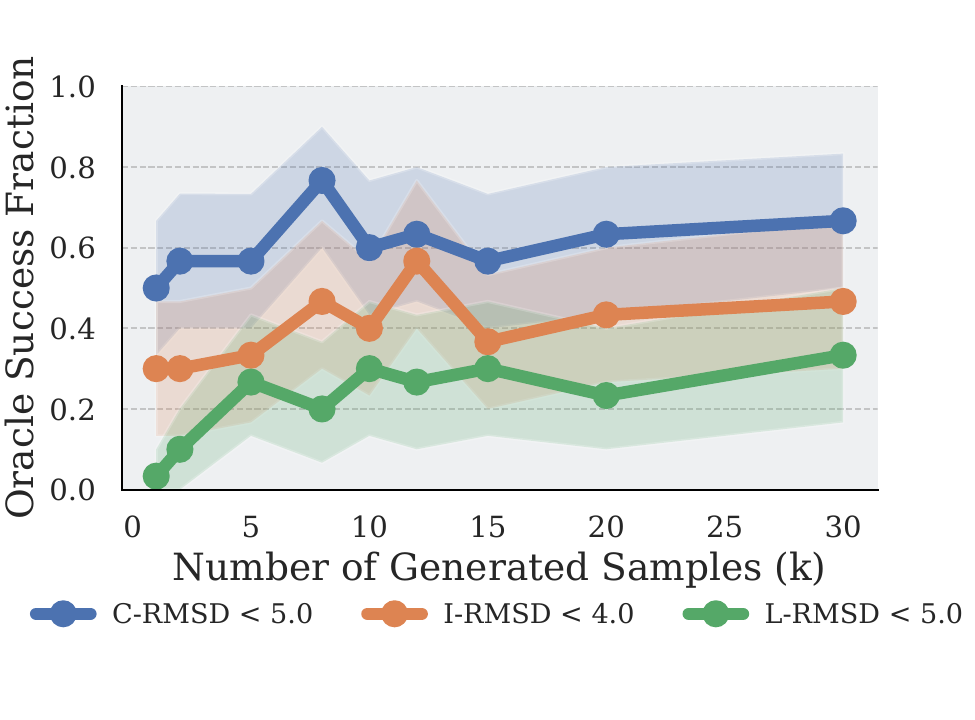}
    \caption{Best-of-$k$ fraction of samples from a guidance-free diffusion model that satisfy quality thresholds with 95\% confidence intervals.}
    \label{fig:success-frac}
\end{figure}

To support the discussion in \Cref{sec:background}, we train a pose diffusion model on the same objective as DiffDock-PP on the DIPS-Het dataset~\citep{wang2023learning} and take increasing numbers of samples $k$ from 1 to 30. We then report the fraction of best-of-$k$ complexes determined by lowest complex RMSD (CRMSD) that satisfy various RMSD thresholds following previous work~\citep{ketata2023diffdockpp,Lensink2007-gd} on 30 random samples from the DIPS-Het test set. See~\Cref{appendix:metrics} for details on these metrics. In \Cref{fig:success-frac}, the fraction of complexes with interface RMSD (IRMSD) $<$ 4\AA\ reaches 50\% only after 10 samples even with perfect selection. The authors of DiffDock-PP report similar behavior in their work, requiring up to 10 samples before the fraction of oracle-chosen poses with CRMSD $<$ 4\AA\ approaches 50\%~\citep{ketata2023diffdockpp}. This suggests that unguided pose diffusion has low sample reliability. Without strong geometric priors, these models need to explore a large and weakly constrained space of potential rigid transforms before arriving at a reasonable pose.

\section{Docking Evaluation Metrics}
\label[appendix]{appendix:metrics}
In this work, we follow the Critical Assessment of Prediction of Interactions (CAPRI)~\citep{Janin2003-ph} and evaluate generated complexes using complex RMSD (C-RMSD), interface RMSD (I-RMSD), and DockQ. Let $\bm{ X} \in \mathbb{R}^{(M + N) \times 3}$ be the set of ground-truth complex coordinates, and let $\bm{\hat X} \in \mathbb{R}^{(M + N) \times 3}$ be the set of predicted complex coordinates aligned with $\bm{X}$ using the Kabsch algorithm. Then, the C-RMSD is defined as
\begin{equation}
    \operatorname{C-RMSD}({\bm X}, \hat{\bm X}) = \sqrt{\frac{1}{M+N}|\bm{X} - \bm{\hat{X}}|_F^2},
\end{equation}
where $|\cdot|_F$ denotes the Frobenius norm. A lower C-RMSD indicates a higher-quality pose. The I-RMSD is defined similarly, except the coordinates considered are restricted to residues that are in contact at the interface of the complex. Here, contact is defined as being within 8\AA.

DockQ is a joint metric combining I-RMSD as well as ligand RMSD (L-RMSD) and $F_{\text{nat}}$. L-RMSD is an RMSD metric based on the coordinates of the binder rather than the complex or the interface, and $F_{\text{nat}}$ is the recall score of the recovered contacts in $\bm{\hat X}$. Formally, the DockQ score of a predicted complex $\bm{\hat X}$ is defined as
\begin{equation}
    \operatorname{DockQ}(\bm{ X},\hat{\bm X}) = \frac{1}{3} \left( F_{\text{nat}} + \frac{1}{1 + \left(\frac{\operatorname{I-RMSD}({\bm X}, \hat{\bm X})}{1.5}\right)^2} + \frac{1}{1 + \left(\frac{\operatorname{L-RMSD}({\bm X}, \hat{\bm X})}{8.5}\right)^2} \right).
\end{equation}
DockQ scores are smooth and range from 0 to 1, with a higher score indicating a more accurate pose.

\section{Model Details}
\label[appendix]{appendix:architecture}
\subsection{$\mathbf{\operatorname{GeomLayer}}$ Details}
\label[appendix]{appendix:geomlayer}
The $\operatorname{GeomLayer}$ layers are based on layers from FrameFlow~\citep{yim2023fast,yim2024improved} with minor modifications. They consist of layers of invariant point attention (IPA)~\citep{AlphaFold2021} from the official FlashIPA~\citep{liu2025flash} repository interwoven with edge updates. We make the following modifications to the FrameFlow layers:
\begin{itemize}
    \item We refrain from using explicit pair embeddings for efficiency and instead compute them as outer products of the 1D sequence and frame features. This amounts to setting \texttt{mode="flash\_1d\_bias"} in FlashIPA.
    \item We replace all layer normalization~\citep{ba2016layernormalization} with RMSNorm~\citep{zhang2019root}.
\end{itemize}
\textbf{Node and Edge Updates.}
 Formally, let $\bm H_\ell \in \mathbb R^{(M+N) \times d}$ be the residue embedding matrix at layer $\ell$, and let $\bm T$ denote the frames of those residues. A full $\operatorname{GeomLayer}$ is defined by a sequence of node and edge updates. We compute node updates via the following equations.
\begin{align}
    &\bm H_{\text{ipa}} = \operatorname{RMSNorm}(\operatorname{FlashIPA}(\bm H_\ell, \bm Z_\ell, \bm T) + \bm H_\ell) \\
    & \bm H_{\text{skip}} = \operatorname{Linear}(\bm H_0) \\
    & \bm H_{\text{in}} = \bm H_{\text{ipa}}\, ||\, \bm H_{\text{skip}} \\
    & \bm H_{\text{trans}} = \operatorname{Transformer}(\bm H_{\text{in}}) \\
    & \bm H_{\text{out}} = \operatorname{Linear}(\bm H_\text{trans}) + \bm H_\ell \label{eq:trans-residual} \\
    & \bm H_{\ell + 1} = \operatorname{MLP}(\bm H_{\text{out}}) \label{eq:final}
\end{align}
Edge updates $\bm Z_\ell$ are then computed via the following equations.
\begin{align}
    & \bm H_{\text{down}} = \operatorname{Linear}(\bm H_{\ell+1}) \\
    & \bm Z_{\text{in}}^{ij}
= \bm H_{\text{down}}^i \,||\, \bm H_{\text{down}}^j
\,||\, \bm Z_\ell^{ij} \\
    & \bm Z_{\ell+1} = \operatorname{RMSNorm}(\operatorname{MLP}(\bm Z_{\text{in}}))
\end{align}
Here, $\bm Z_\ell^{ij}$ is a virtual pairwise edge feature formed as the rank-$r$ outer product
\begin{align}
    \bm Z_{\ell}^{ij}
    = \sum_{k=1}^{r} \bm Z_{\ell}^{1,i,k} \odot \bm Z_{\ell}^{2,j,k}.
    \label{eq:implicit-pair}
\end{align}
FlashIPA consumes the factorized representations $\bm Z_{\ell}^{1}$ and $\bm Z_{\ell}^{2}$ directly without materializing a full pair embedding matrix.

\textbf{Pairwise Features.} In \texttt{mode="flash\_1d\_bias"}, the factor streams are computed by the FlashIPA edge
embedder as functions of (1) node embeddings, (2) absolute sequence position, and
(3) local geometric neighborhoods. First, we compute node-conditioned factors by a linear projection and reshape into two streams:
\begin{align}
    \bm p_i &= \operatorname{Linear}(\bm h_{\ell}^i)
    \in \mathbb{R}^{2 \times r \times d}.
\end{align}
Next, we compute an absolute position embedding $\bm e_i$ (sinusoidal index embedding) and project it into two factor streams:
\begin{align}
    \bm e_i &= \operatorname{Linear}(\operatorname{IndexEmbed}(i))
    \in \mathbb{R}^{2 \times r \times d}.
\end{align}
We then incorporate local geometry using $k$-nearest-neighbor distograms. Specifically, for each residue $i$ we compute KNN indices and binned distances
\begin{align}
    (\bm d_i, \bm n_i) &= \operatorname{DistogramKNN}(\bm t_\ell, i; k),
\end{align}
embed the neighbor indices, concatenate with the binned distances, and linearly project to two factor streams:
\begin{align}
    \bm g_i
    &= \operatorname{Linear}\!\Big( [\bm d_i,\ \operatorname{IndexEmbed}(\bm n_i)] \Big)
    \in \mathbb{R}^{2 \times r \times d}.
\end{align}
Finally, we concatenate these per-residue features and pass them through a shared MLP with RMSNorm to obtain the two edge factor streams:
\begin{align}
    \left[\bm z_{\ell}^{1,i}, \bm z_{\ell}^{2,i}\right]
    &= \operatorname{RMSNorm}\!\Big(
        \operatorname{MLP}_{\text{edge}}\big(
        \left[\bm p_i,\ \bm e_i,\ \bm g_i\right]
        \big)
    \Big),
\end{align}
where $\bm z_{\ell}^{1,i}, \bm z_{\ell}^{2,i} \in \mathbb{R}^{r \times d}$. In \textsc{GuideDock}, we use $r = 2$. More details on how these embeddings are used for a virtual pair embedding are below in \Cref{appendix:flashipa}.

\subsection{FlashIPA}
\label[appendix]{appendix:flashipa}

IPA generates residue embeddings from coordinate frames $\bm T_i$ and sequence features $\bm s_i$. For each attention head $h$, the algorithm combines scalar queries, keys, and values ($\bm q_i^h, \bm k_i^h, \bm v_i^h$) with Euclidean query, key, and value vectors ($\bm{\vec{q}}_i^{hp}$, $\bm{\vec{k}}_i^{hp}$, $\bm{\vec{v}}_i^{hp}$), where $p$ denotes a point index. FlashIPA accelerates IPA by computing attention weights block-wise with an online algorithm similar to Flash Attention~\citep{dao2022flashattention}. Its key modification is a low-rank factorization of pair features that enables compatibility with Flash Attention primitives. We show the full algorithm from~\citet{liu2025flash} in \Cref{alg:ipa-flash}, which we adopt without modification.
\begin{algorithm}
\caption{FlashIPA with factorized pair representations}
\label[appendix]{alg:ipa-flash}
Given input sequence $\bm{s}\in \mathbb R^{L\times d_{in}}$, factorized pair representation $\bm{z}_{ij}=\bm{z}_i^{1\,\intercal}\bm{z}_j^2$ (where $\bm{z}^1, \bm{z}^2 \in \mathbb R^{L\times r\times d_z}$ and $\bm{z} \in \mathbb R^{L\times d_z}$), frames $T_i=\left(R_i,\bm{t}_i\right), \forall i,j\in\{1,...,L\}$

\begin{algorithmic}[1]

\State $\bm{q}_i^h, \vec{\bm{q}}_i^{hp}, \bm{k}_i^h, \vec{\bm{k}}_i^{hp}, \bm{v}_i^h, \vec{\bm{v}}_i^{hp} \leftarrow \textrm{Linear}\left(\bm{s}_i\right)$

\State $\bm{b}_i^{h1} \leftarrow \textrm{Linear}\left(\bm{z}_i^1\right)$

\State $\bm{b}_i^{h2} \leftarrow \textrm{Linear}\left(\bm{z}_i^2\right)$

\State $\hat{\bm{q}}_i^h \gets \text{concat} \left( \bm{q}_i^h, \left\{ T_i \circ \vec{\bm{q}}_i^{hp} \right\}_{p=1}^{N_{\text{Query}}}, \left\{ \left \lVert T_i \circ \vec{\bm{q}}_i^{hp} \right\rVert_2^2 \right\}_{p=1}^{N_{\text{Query}}}, \bm{1}_{N_{\text{Query}}}, \bm{b}_i^{h1} \right)$

\State $\hat{\bm{k}}_i^h \gets \text{concat} \left( 
    \frac{w_L}{\sqrt{c}} \bm{k}_i^h, 
    \left\{ \gamma^h w_L w_C T_i \circ \vec{\bm{k}}_i^{hp} \right\}_{p=1}^{N_{\text{Query}}},
    \frac{-\gamma^h w_L w_C}{2} \bm{1}_{N_{\text{Query}}}, 
    \left\{ \frac{-\gamma^h w_L w_C}{2} \left\lVert T_i \circ \vec{\bm{k}}_i^{hp} \right\rVert_2^2 \right\}_{p=1}^{N_{\text{Query}}},
    \bm{b}_i^{h2} 
\right)$

\State $\hat{\bm{v}}_i^h \gets \text{concat} \left( \bm{v}_i^h, \left\{ T_i \circ \vec{\bm{v}}_i^{hp} \right\}_{p=1}^{N_{\text{Values}}}, \bm{z}_i^2 \right)$

\State $\hat{\bm{o}}_i^h \gets \text{FlashAttention}(\hat{\bm{Q}}^h, \hat{\bm{K}}^h, \hat{\bm{V}}^h)_i$

\State $\bm{o}_i^h, \vec{\bm{o}}_i^{hp}, \tilde{\bm{o}}_i^h \gets \text{split}(\hat{\bm{o}}_i^h)$

\State $\tilde{\bm{o}}_i^{h} \leftarrow \bm{z}_i^{1\,\intercal}\tilde{\bm{o}}_i^{h}$

\State $\bm{\tilde{s}}_i \gets \text{Linear}\left( \text{concat}_{h,p} \left( \tilde{\bm{o}}_i^h, \bm{o}_i^h, \vec{\bm{o}}_i^{hp}, \left\lVert \vec{\bm{o}}_i^{hp} \right\rVert_2 \right) \right)$

\State Return $\bm{\tilde{s}}$
\end{algorithmic}
\end{algorithm}

In all components of \textsc{GuideDock}, we use the hyperparameters detailed in \Cref{tab:ipa_hyperparams}. 

\subsection{Pose Diffusion Model}
\label[appendix]{appendix:pose-diffusion}
\textbf{Cross Attention Mechanism.} Given initial binder and receptor embeddings $\bm F_B \in \mathbb{R}^{M \times d}$ and $\bm F_R \in \mathbb{R}^{N \times d}$,
we first compute the receptor-informed binder features as
\begin{equation}
    \bm F_B = \operatorname{Softmax}\left(\frac{(\bm F_R \bm W_K)(\bm F_B \bm W_Q)^\top}{\sqrt{d}} + \bm \phi \right) \bm F_R \bm W_V
\end{equation}
and similarly for the binder-informed receptor embeddings $\bm F_R$. Here, $\bm W_{\{Q, K, V\}}$ are query, key, and value projections, and $\bm \phi \in \mathbb{R}^{M \times N}$ is a learnable attention bias matrix where $\bm \phi_{ij} = \operatorname{Linear}(\operatorname{GELU}(\bm e_{ij}))$, and $\bm e_{ij} \in \mathbb{R}^{b}$ is a vector of radial basis expansions of the inter-residue distance $d_{ij}$:
\begin{equation}
\label{eq:distances}
    \left[\bm e_{ij}\right]_k = \exp \left(-\gamma \lVert d_{ij} - \mu_k\rVert^2\right), \quad k \in \{1, \cdots, b\}.
\end{equation}
This enables geometry-aware cross-chain feature interactions.

\textbf{Noise Conditioning.} To inject timestep information into our score network, we compute noise embeddings $\bm P_t \in \mathbb{R}^{(M+N) \times d}$ using a 2-layer MLP on the same sinusoidal embeddings as~\citet{vaswani2017attention} broadcasted over the complex's sequence dimension. We condition each $\operatorname{GeomLayer}$ by inserting $\bm P_t$ into the node update in \Cref{eq:trans-residual,eq:final}:
\begin{align}
    & \bm h_{\text{out}}
    &= \operatorname{AddGate}(\operatorname{Linear}(\bm h_{\text{trans}}) + \bm h_\ell, \bm P_t)
    \tag{\ref{eq:trans-residual}$^\ast$}
    \label{eq:trans-residual-star} \\
    \bm h_{\ell+1}
    &= \operatorname{AddGate}(\operatorname{MLP}(\bm h_{\text{out}}), \bm P_t)
    \tag{\ref{eq:final}$^\ast$}
    \label{eq:final-star} 
\end{align}
Here, $\operatorname{AddGate}(\bm X, \bm Y)$ is defined by the following additive residual gate from~\citet{shi2021masked}:
\begin{align}
    \operatorname{AddGate}(\bm X, \bm Y)
    &= \bm X \odot \bm G + \bm Y \odot (\bm 1 - \bm G), \\
    \bm G 
    &= \sigma\!\left(
        \operatorname{Linear}\!\big(
        [\bm X, \bm Y, \bm X - \bm Y]
        \big)
    \right).
\end{align}
\textbf{Score Heads.} To compute the rotational and translational scores, we first post-process the residue embeddings using
\begin{equation}
    \bm H_C' = \operatorname{Transformer}(\operatorname{LayerNorm}(\bm H_C + \bm F_C)). \label{eq:post-trans}
\end{equation}
Then, we conduct mean pooling along the sequence dimension to acquire binder and receptor embeddings via
\begin{equation}
    \bm H''_B = \frac{1}{M} \sum_{i=1}^M\bm H_B';\quad \bm H_R'' = \frac{1}{N}\sum_{i=1}^N\bm H_R'
\end{equation}
where $\bm H_B', \bm H_R'$ are the binder and residue subsets of $\bm H_C'$. For score computation, we then obtain a complex embedding with $\bm H_C'' = \operatorname{MLP}(\bm H_B''\, ||\, \bm H_R'') \in \mathbb{R}^{d}$ and compute vectors in $\mathbb R^3$ via noise-conditioned vector heads,
\begin{align}
    \bm f_{\mathrm{tr}} = \operatorname{VectorHead}_{\mathrm{tr}}\!\left(
        \bm H_C'',\; \bm P_t
    \right);\quad 
    \bm f_{\mathrm{rot}} = \operatorname{VectorHead}_{\mathrm{rot}}\!\left(
        \bm H_C'',\; \bm P_t
    \right),
\end{align}
where each $\operatorname{VectorHead}$ is a separate gated residual MLP with a Swish activation~\citep{ramachandran2017searching}. We decompose each vector into a direction and magnitude by normalizing,
\begin{align}
    \hat{\bm f}_{\mathrm{tr}} = \frac{\bm f_{\mathrm{tr}}}{\|\bm f_{\mathrm{tr}}\|};\quad \hat{\bm f}_{\mathrm{rot}} = \frac{\bm f_{\mathrm{rot}}}{\|\bm f_{\mathrm{rot}}\|},
\end{align}
and pass the magnitudes to noise-conditioned scalar heads to obtain scale factors,
\begin{align}
    s_{\mathrm{tr}} = \operatorname{ScalarHead}_{\mathrm{tr}}\!\left(
        \|\bm f_{\mathrm{tr}}\|,\; \bm P_t
    \right);\quad  s_{\mathrm{rot}} = \operatorname{ScalarHead}_{\mathrm{rot}}\!\left(
        \|\bm f_{\mathrm{rot}}\|,\; \bm P_t
    \right),
\end{align}
where each $\operatorname{ScalarHead}$ is a separate bias-free version of each $\operatorname{VectorHead}$. Finally, the predicted translational and rotational scores are given by
\begin{align}
    \hat{\bm s}_{\mathrm{tr}} = \frac{s_{\mathrm{tr}}}{\sigma_{\mathrm{tr}}}\, \hat{\bm f}_{\mathrm{tr}};\quad \hat{\bm s}_{\mathrm{rot}} = s_{\mathrm{rot}}\, \mathcal S(\sigma_{\mathrm{rot}})\, \hat{\bm f}_{\mathrm{rot}},
\end{align}
where $\sigma_{\mathrm{tr}}$ and $\sigma_{\mathrm{rot}}$ denote the translational and rotational noise scales, respectively, and $\mathcal S(\cdot)$ denotes the root-mean-square norm of $\mathrm{IGSO}(3)$ at the corresponding noise level, which
accounts for the geometry of the rotation manifold, following~\citet{corso2023diffdock,ketata2023diffdockpp}. 

\textbf{Training.} As discussed in \Cref{sec:architecture}, we train our pose diffusion model on a denoising score matching loss. For $N$ binders and $T$ sampled timesteps from $\mathcal U(0, 1)$, we minimize the translational score matching loss $\mathcal L_{\mathrm{tr}}$ and rotational score matching loss $\mathcal L_{\mathrm{rot}}$ defined by:
\begin{align}
    \mathcal L_{\mathrm{tr}} = \frac{1}{N}\frac{1}{T}\sum_{i=1}^N \sum_{t=1}^T\left\lVert \hat{\bm{s}}_\mathrm{tr} - \nabla_{\bm x_i^{(t)}}\log p_{t}\left(\bm x_i^{(t)} \mid \bm x_i^{(0)}\right)\right\rVert^2, \\
    \mathcal L_{\mathrm{rot}} = \frac{1}{N}\frac{1}{T}\sum_{i=1}^N \sum_{t=1}^T\left\lVert \hat{\bm{s}}_\mathrm{rot} - \nabla_{\bm R_i^{(t)}}\log p_{t}\left(\bm R_i^{(t)} \mid \bm R_i^{(0)}\right)\right\rVert^2.
\end{align}
We witnessed severe instability with just the sum of these losses. To counteract this, we make the following modifications:
\begin{itemize}
    \item We multiply $\mathcal L_{\mathrm{tr}}$ with $\lambda_t = (1-e^{-t})/e^{-t/2}$, which is a time-weighted decay to enhance stability near low noise levels~\citep{yim2023se3}.
    \item  We add a backbone coordinate MSE loss $\mathcal L_{\mathrm{bb}}$ only for time steps $t < 0.2$ to enforce stable predictions. Following~\citet{yim2023fast}, this loss is defined as
    \begin{equation}
        \mathcal L_{\mathrm{bb}} = \frac{1}{N} \sum_{i=1}^N (\bm X_i -\hat{\bm X_i})^2,
    \end{equation}
    where $\hat{\bm X_i}$ is predicted by a linear head using the binder features $\bm H_B'$ from \Cref{eq:post-trans}.

    \item Instead of forming each batch from $N$ different complexes, we form each batch from $T$ different timesteps sampled from $\mathcal U(0, 1)$ for one complex at a time.
\end{itemize}

Finally, the final loss function for the pose diffusion model is
\begin{equation}
    \mathcal{L}_\mathrm{pose} = \mathcal{L}_{\mathrm{tr}} + \mathcal{L}_{\mathrm{rot}} + \lambda_{\mathrm {bb}} \mathcal L_{\mathrm{bb}} 
\end{equation}
where $\lambda_{\mathrm {bb}} = 0.2$ is a balancing hyperparameter. \Cref{tab:hyperparams} details the other relevant training hyperparameters as well as the gradient step sizes from \Cref{eq:new-weight} $\alpha_{\text{tr}}$ and $\alpha_{\text{rot}}$.

\begin{table}[t]
    \centering
    \caption{Pose Diffusion Model Hyperparameters.}
    \label{tab:pose_model_hyperparams}

    \begin{subtable}[t]{0.48\linewidth}
        \centering
        \small
        \setlength{\tabcolsep}{6pt}
        \caption{Core hyperparameters.}
        \label{tab:hyperparams}
        \begin{tabular}{ll}
            \toprule
            \textbf{Hyperparameter} & \textbf{Value} \\
            \midrule
            Gradient clip norm & 1 \\
            Hidden dimension & 160 \\
            Initialization & Kaiming uniform~\citep{he2015delving} \\
            Optimizer & Adam~\citep{kingma2015adam} \\
            Weight decay & $1\times10^{-5}$ \\
            Learning rate & $5 \times 10^{-5}$ \\
            Adam $\beta_1, \beta_2$ & $0.9,\ 0.999$ \\
            Batch size & 8 \\
            Number of $\operatorname{GeomLayer}$ layers & 9 \\
            Translational noise scale $\sigma_{\mathrm{tr}}$ & 20 \\
            Rotational noise scale $\sigma_{\mathrm{rot}}$ & 1.5 \\
            Translational step size $\alpha_{\text{tr}}$ & 2.0 \\
            Rotational step size $\alpha_{\text{rot}}$ & 5.0 \\
            \bottomrule
        \end{tabular}
    \end{subtable}
    \begin{subtable}[t]{0.48\linewidth}
        \centering
        \small
        \setlength{\tabcolsep}{6pt}
        \caption{Invariant Point Attention (IPA).}
        \label{tab:ipa_hyperparams}
        \begin{tabular}{ll}
            \toprule
            \textbf{Hyperparameter} & \textbf{Value} \\
            \midrule
            Attention heads & 8 \\
            Query points & 8 \\
            Point values & 12 \\
            Distogram bins & 22 \\
            Nearest neighbors & 20 \\
            \bottomrule
        \end{tabular}
    \end{subtable}
\end{table}

\subsection{Distance VAE}
\label[appendix]{appendix:vae}
\textbf{Architecture.} In the distance VAE, we reuse the same $\operatorname{GeomLayer}$ architecture for encoding geometric features of each binder and receptor chain independently. To prevent the leakage of any ground-truth interface information and distances, we randomly rotate and translate the binder with variance $\sigma_{\mathrm{rot}}$ and $\sigma_{\mathrm{tr}}$ before passing them into any frame-aware layers.

\textbf{Distance Prediction.} We encountered instabilities and poor performance when predicting raw ground-truth inter-chain residue distances. To remedy this, we whiten the target distances according to the DIPS-Het training set's mean and standard deviation via $(d_{ij}-\mu_d)/\sigma_d$. We then predict this normalized target during training and denormalize the output of our neural network during distance prediction.
Let $\bm H_i$ and $\bm H_j$ denote the final decoder embeddings for residues $i$ and $j$. Pairwise distances are predicted with a two-layer MLP:
\begin{equation}
    \hat {\bm D}_{ij} = \operatorname{MLP}(\bm H_i\ ||\ \bm H_j\ ||\ \bm w_{ij}(\bm H_i \otimes \bm H_j)),
\end{equation}
where $||$ denotes concatenation, $\otimes$ is the outer product, and $\bm w_{ij} = \operatorname{Linear}(\bm Z_i \otimes \bm Z_j)$ is a residual weight from latent embeddings.

\textbf{Training Details.} We train our VAE with the core distance prediction MSE loss $\mathcal L_{\mathrm{MSE}}$:
\begin{equation}
    \mathcal L_{\mathrm{MSE}} = \frac{1}{M\times N}\sum_{i \in B, j \in R} (\bm D_{ij}-\hat{\bm D}_{ij})^2.
\end{equation}

To encourage the preservation of chemical information of each residue, we add a cross-entropy loss $\mathcal L_{\mathrm{id}}$ for predicting amino acid residue identities defined by
\begin{equation}
    \mathcal L_{\mathrm{id}} = \frac{1}{M+N}\sum_{i \in C} \operatorname{CE}(a_i, \hat{a}_i); \quad \hat{a}_i = \operatorname{Linear(\bm H_i)}
\end{equation}
where $a_i$ stands for the amino acid identity of residue $i$ in the complex. Finally, we add a per-channel KL divergence penalty $\mathcal L_{\mathrm{KL}}$ following~\citet{rombach2022high}:
\begin{equation}
    \mathcal L_{\mathrm{KL}} = \frac{1}{M+N}\sum_{i\in C} D_{\mathrm{KL}}(\mathcal N(\bm Z_i; \mu_{\bm Z_i}, \sigma_{\bm Z_i})\ \vert\vert\ \mathcal N(0, 1)^d).
\end{equation}
The final combined loss for the VAE is then
\begin{equation}
    \mathcal L_{\mathrm{vae}} = \mathcal L_{\mathrm{MSE}} + \lambda_{\mathrm{id}} \mathcal L_ {\mathrm{id}} + \lambda_{\mathrm{KL}} \mathcal L_{\mathrm{KL}}
\end{equation}
where $\lambda_{\mathrm{id}} = 0.005$, and $\lambda_{\mathrm{KL}} = 0.001$. To improve performance, we chose to only introduce the KL loss with a sigmoid schedule~\citep{bowman2016generating} starting at 8000 steps. See \Cref{tab:vae-hyperparams} for other hyperparameter settings.

\begin{table}[t]
    \centering
    \caption{VAE and Flow Matching Model Hyperparameters.}
    \label{tab:vae_flow_model_hyperparams}

    \begin{subtable}[t]{0.45\linewidth}
        \centering
        \small
        \setlength{\tabcolsep}{6pt}
        \caption{VAE.}
        \label{tab:vae-hyperparams}
        \setlength{\tabcolsep}{6pt}
        \resizebox{\textwidth}{!}{
        \begin{tabular}{ll}
            \toprule
            \textbf{Hyperparameter} & \textbf{Value} \\
            \midrule
            Gradient clip norm & 1 \\
            Hidden dimension & 96 \\
            Initialization & Uniform \\
            Optimizer & AdamW~\citep{loshchilov2018decoupled} \\
            Weight decay & $1\times10^{-2}$ \\
            Learning rate & $1 \times 10^{-4}$ \\
            Adam $\beta_1, \beta_2$ & $0.9,\ 0.999$ \\
            Batch size & 8 \\
            Number of $\operatorname{GeomLayer}$ layers & 5 \\
            Number of transformer blocks & 8 \\
            Number of transformer attention heads & 8 \\
            Latent dimension & 8 \\
            \bottomrule
        \end{tabular}
        }
    \end{subtable}

    \begin{subtable}[t]{0.45\linewidth}
        \centering
        \small
        \setlength{\tabcolsep}{6pt}
        \caption{Latent Flow Matching.}
        \label{tab:fm-hyperparams}
        \setlength{\tabcolsep}{6pt}
        \resizebox{\textwidth}{!}{
        \begin{tabular}{ll}
            \toprule
            \textbf{Hyperparameter} & \textbf{Value} \\
            \midrule
            Gradient clip norm & 10 \\
            Hidden dimension & 128 \\
            Initialization & Uniform \\
            Optimizer & AdamW~\citep{loshchilov2018decoupled} \\
            Weight decay & $1\times10^{-2}$ \\
            Learning rate & $1 \times 10^{-4}$ \\
            Adam $\beta_1, \beta_2$ & $0.9,\ 0.999$ \\
            Batch size & 8 \\
            Number of DiT blocks & 7 \\
            Number of DiT attention heads & 16 \\
            Number of transformer blocks & 5 \\
            Number of transformer attention heads & 8 \\
            Conditioning dropout $p_\varnothing$ & 0.2 \\
            Guidance scale $\gamma$ & 10 \\
            \bottomrule
        \end{tabular}}
    \end{subtable}
\end{table}

\subsection{Distance Map Latent Flow Matching Model}
\label[appendix]{appendix:flow-matching}
\textbf{Architecture.} Unlike the VAE and pose diffusion model, we do not use IPA-based layers in the latent flow matching model since it works exclusively in latent space. The DiT architecture is largely unmodified, introducing the noise embedding via AdaLNZero layers and adding protein sequence information through residual connections in each DiT block.

\textbf{Training Details.}
We train our latent flow matching model with the standard flow matching loss~\citep{lipman2023flow}
\begin{equation}
   \mathcal L_{\mathrm{fm}} = \frac{1}{(1-t)^2}\, \frac{1}{M+N} \sum_{r \in C}\lVert \bm z_1^{(r)} - \hat{\bm z}_1^{(r)} \rVert^2,
\end{equation}
where $\bm z_1^{(r)} \in \mathbb{R}^d$ denotes the latent vector of residue $r$. During training, with probability $p_\varnothing$, we replace the protein conditioning features with a learnable null context embedding $\bm c_\varnothing$ to balance unconditional and conditional generation. During sampling, the strength of the conditioning is controlled by a guidance scale hyperparameter $\gamma$ via
\begin{equation}
    \bm {\hat{Z}}_1 = (1-\gamma) \bm {\hat{Z}}_\text{uncond} + \gamma \bm {\hat{Z}}_\text{cond}
\end{equation}
where $\bm{\hat{Z}}_\text{uncond} = g_\phi(\bm Z_t, t, \bm c_\varnothing)$ and $\bm{\hat{Z}}_\text{cond} = g_\phi(\bm Z_t, t, \bm F_C)$. Our flow matching model achieves the best performance with strong guidance hyperparameters $p_\varnothing = 0.2$ and guidance scale $\gamma = 10.$ See \Cref{tab:fm-hyperparams} for other hyperparameter settings.

\section{Ablation Studies}
\subsection{Distance Potential Guidance Ablation}

In this section, we study the effect of distance potential guidance in \textsc{GuideDock}. Across datasets, we compare performance with guidance, without guidance using only the backbone pose diffusion model, and with guidance from ground-truth distance maps instead of the latent flow matching model. \Cref{tab:ablation-guidance} shows that potential guidance improves performance across all metrics. The ground-truth distance-map condition is an oracle setting, but it provides useful evidence that more accurate interface geometry could translate into substantially better rigid pose recovery.

\label[appendix]{appendix:ablation-studies}
\begin{table}[H]
    \caption{Ablation study on the effect of distance guidance.}
    \label{tab:ablation-guidance}
    \centering
    \setlength{\tabcolsep}{5pt}
    \resizebox{\textwidth}{!}{
        \begin{tabular}{llcccccccccc}
            \toprule
            & & \multicolumn{3}{c}{\textbf{CRMSD} $\bm \downarrow$}
            & \multicolumn{3}{c}{\textbf{IRMSD} $\bm \downarrow$}
            & \multicolumn{3}{c}{\textbf{DockQ} $\bm \uparrow$} \\
            \cmidrule(lr){3-5} \cmidrule(lr){6-8} \cmidrule(lr){9-11}
            \textbf{Dataset} & \textbf{Method}
            & Mean & Median & Std
            & Mean & Median & Std
            & Mean & Median & Std \\
            \midrule
            \multirow{3}{*}{DIPS-Het}
            & With guidance & 8.17 & 5.94 & 7.29 & 8.95 & 6.68 & 7.71 & 0.27 & 0.16 & 0.28 \\
            & No guidance   & 8.73 & 6.38 & 7.55 & 9.70 & 7.90 & 7.76 & 0.20 & 0.12 & 0.20 \\
            & Ground truth $\mathbf{D}$ & 1.98 & 0.92 & 2.90 & 2.18 & 1.06 & 2.77 & 0.65 & 0.76 & 0.31 \\
            \midrule
            \multirow{3}{*}{DB5.5}
            & With guidance & 11.46 & 11.52 & 4.98 & 11.40 & 10.74 & 5.15 & 0.09 & 0.05 & 0.10 \\
            & No guidance   & 14.86 & 14.09 & 5.96 & 14.08 & 13.27 & 5.72 & 0.05 & 0.03 & 0.07 \\
            & Ground truth $\mathbf{D}$ & 3.20 & 2.49 & 2.07 & 3.32 & 2.85 & 2.03 & 0.38 & 0.41 & 0.23 \\
            \bottomrule
        \end{tabular}
    }
\end{table}

\subsection{Generative Distance Model Ablation}

In this section, we compare our generative distance model with a simple MLP regressor that directly predicts the inter-chain residue distance map from the same input features. As shown in \Cref{tab:regressor-ablation}, the regressor underperforms the generative model across all metrics and datasets in our experiments. This result does not rule out stronger deterministic distance predictors, but it supports the practical value of the current generative design. A further benefit of the generative model is that sampled distance maps can be used to diversify candidate poses, as shown in \Cref{appendix:sensitivity-studies}.
\begin{table}[H]
    \caption{Ablation study comparing our generative distance model with a simple MLP regressor.}
    \label{tab:regressor-ablation}
    \centering
    \setlength{\tabcolsep}{4pt}
    \begin{tabular}{llcccccccccc}
    \toprule
    & & \multicolumn{3}{c}{\textbf{CRMSD} $\bm \downarrow$}
    & \multicolumn{3}{c}{\textbf{IRMSD} $\bm \downarrow$}
    & \multicolumn{3}{c}{\textbf{DockQ} $\bm \uparrow$} \\
    \cmidrule(lr){3-5} \cmidrule(lr){6-8} \cmidrule(lr){9-11}
    \textbf{Dataset} & \textbf{Method}
    & Mean & Median & Std
    & Mean & Median & Std
    & Mean & Median & Std \\
    \midrule
    \multirow{2}{*}{DIPS-Het}
    & MLP regressor     & 8.62 & 6.73 & 7.22 & 9.32 & 7.66 & 7.41 & 0.24 & 0.12 & 0.24 \\
    & Generative (ours) & 8.17 & 5.94 & 7.29 & 8.95 & 6.68 & 7.71 & 0.27 & 0.16 & 0.28 \\
    \midrule
    \multirow{2}{*}{DB5.5}
    & MLP regressor     & 12.84 & 11.92 & 5.56 & 12.82 & 12.27 & 5.58 & 0.06 & 0.04 & 0.04 \\
    & Generative (ours) & 11.46 & 11.52 & 4.98 & 11.40 & 10.74 & 5.15 & 0.09 & 0.05 & 0.10 \\
    \bottomrule
    \end{tabular}
\end{table}

\section{Sensitivity Studies}
\label[appendix]{appendix:sensitivity-studies}
\begin{figure}
    \centering
    \begin{subfigure}[t]{0.48\linewidth}
        \centering
        \includegraphics[width=\linewidth]{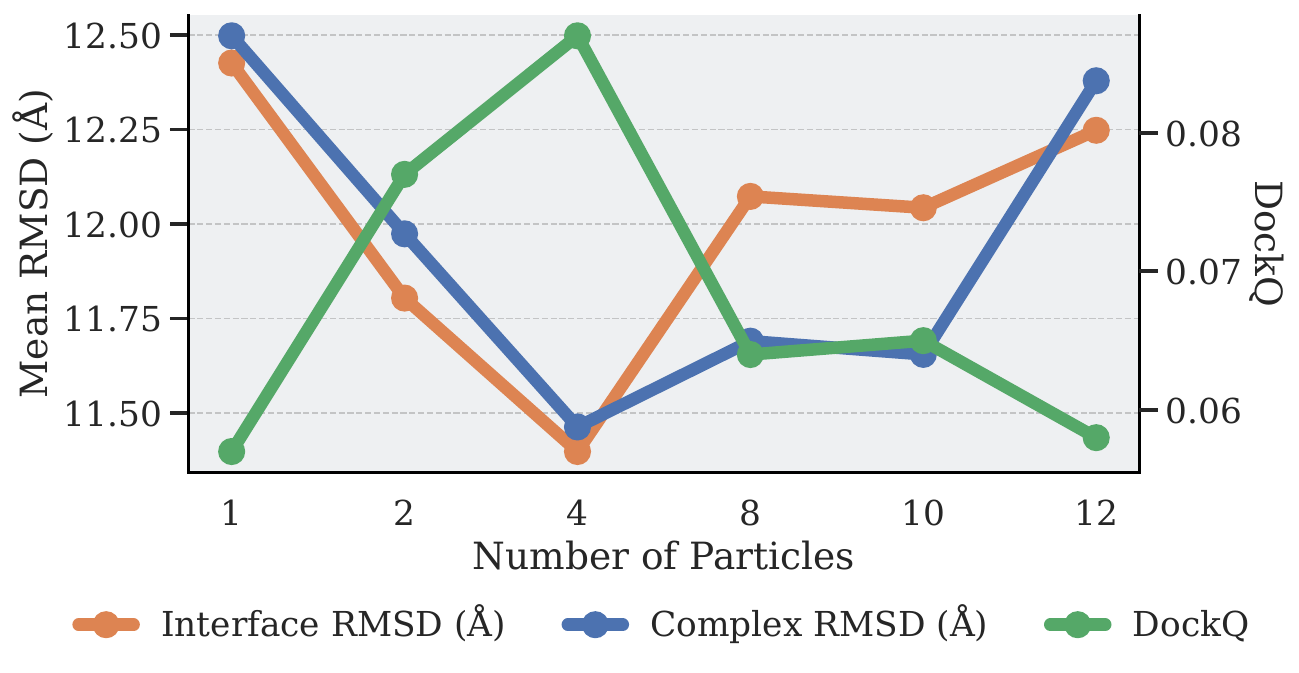}
        \caption{Mean performance on DB5.5 versus number of particles used in FK steering.}
        \label{fig:particle-sensitivity}
    \end{subfigure}
    \hfill
    \begin{subfigure}[t]{0.48\linewidth}
        \centering
        \includegraphics[width=\linewidth]{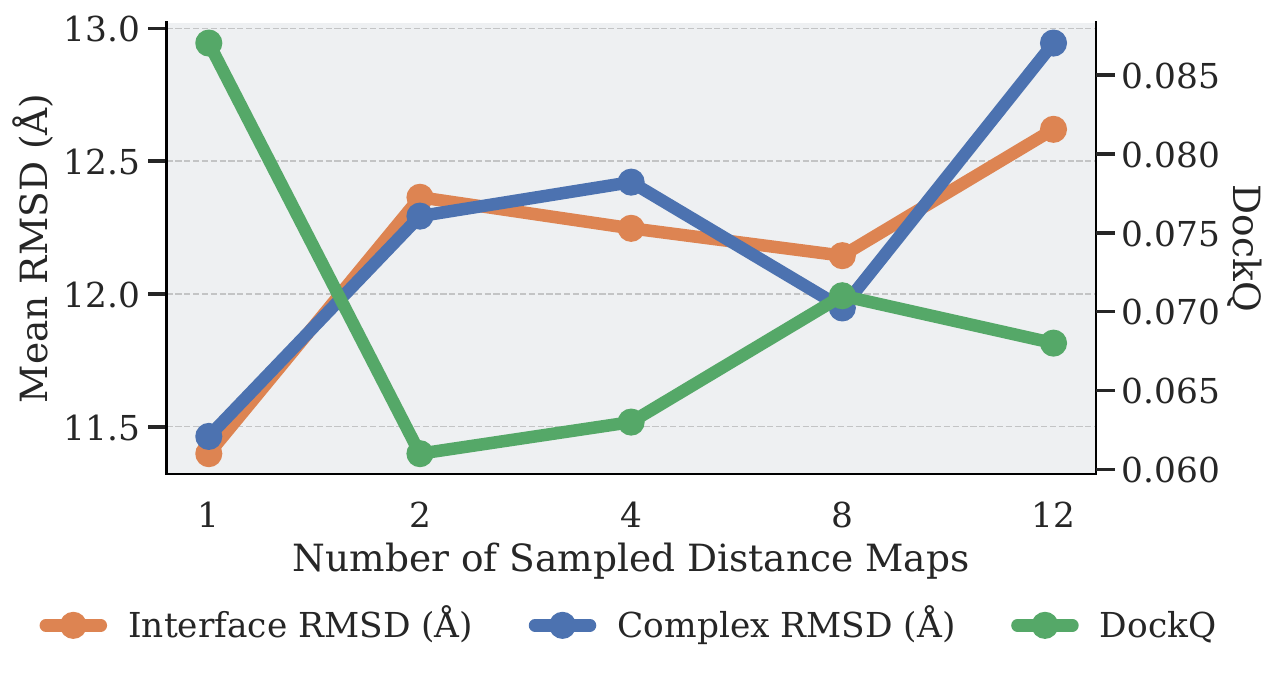}
        \caption{Mean performance on DB5.5 versus number of distance maps sampled and averaged.}
        \label{fig:nD-sensitivity}
    \end{subfigure}
    \caption{{DB5.5 sensitivity to (a) the number of FK particles and (b) the number of sampled distance maps averaged for guidance.}}
\end{figure}
\begin{figure}
    \centering
    \includegraphics[width=0.7\linewidth]{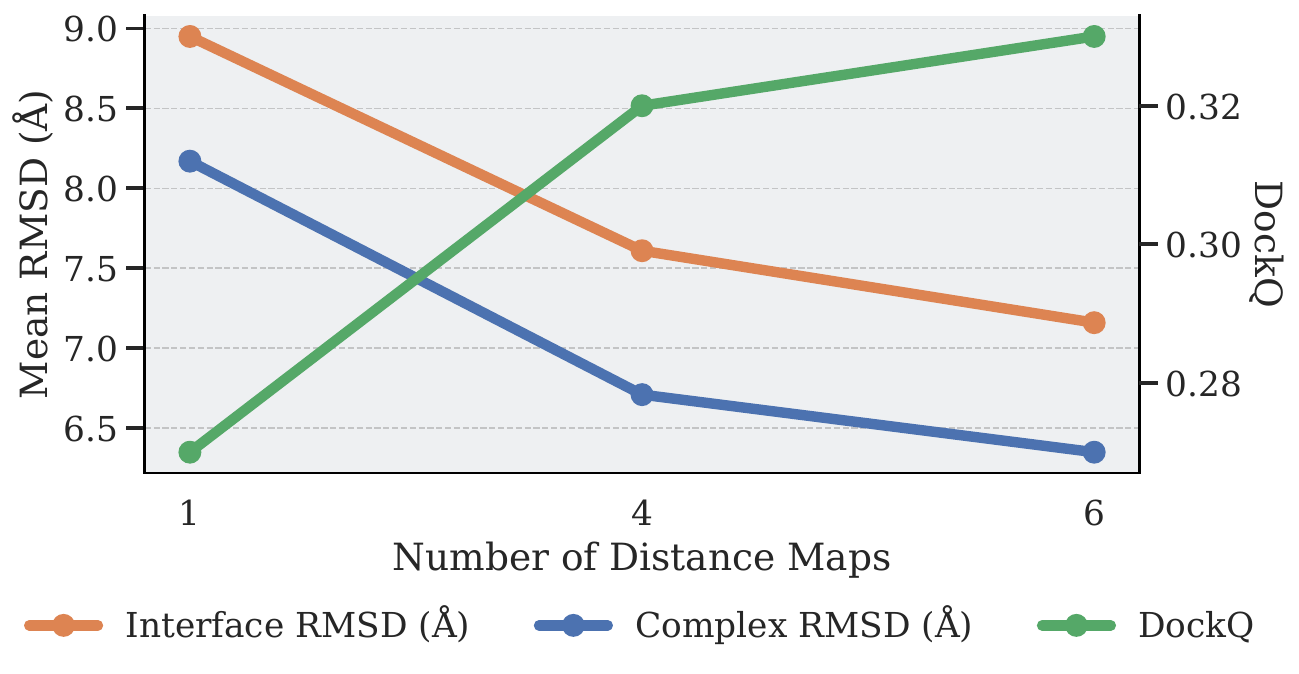}
    \caption{Mean top-1 performance on DIPS-Het versus number of distance maps sampled.}
    \label{fig:nD-diversity}
\end{figure}

\subsection{Particle and Distance Map Sensitivity Studies}
Here, we study the effects of the number of particles used in FK steering and the number of sampled distance maps used for guidance. \Cref{fig:particle-sensitivity} shows that the best performance occurs around 4 particles, which is the value used in our experiments. Beyond 4 particles, performance quickly plateaus and does not recover. This suggests that a small set of high-quality pose candidates may be sufficient for docking, whereas increasing particle diversity alone is not necessarily beneficial. Efficiency also decreases as the number of particles increases, with runtime reaching 25 seconds per complex when sampling 12 particles.

\Cref{fig:nD-sensitivity} shows a similar pattern: performance decreases as more distance maps are sampled and averaged for guidance. In this sensitivity study, sampled distance maps are averaged before being passed to the guidance equations in \Cref{sec:method}. This averaging likely causes the performance drop because it can create smeared constraints that blur contacts and non-contacts. In contrast, using sampled distance maps as separate seeds to diversify generated poses improves performance across metrics. In \Cref{fig:nD-diversity}, we plot RMSD and DockQ against the number of generated distance maps, each corresponding to one pose. The metrics generally improve as the number of distance map-conditioned samples increases, consistent with the multi-modal nature of docking: high-quality poses tend to lie in sharp, well-separated modes defined by residue-residue constraints. Averaging distance maps blurs these constraints, whereas sampling multiple maps allows each run to explore a distinct mode.

\subsection{Protein Language Model Embedding Sensitivity Study}
\label[appendix]{appendix:plm-sensitivity}
\begin{table}[H]
\caption{Performance Difference between ESM-2-650M and E1-600M embeddings.}
\label{tab:plm-sensitivity}
\centering
\setlength{\tabcolsep}{4pt}
\begin{tabular}{llcccccccccc}
\toprule
& & \multicolumn{3}{c}{\textbf{CRMSD} $\bm \downarrow$}
& \multicolumn{3}{c}{\textbf{IRMSD} $\bm \downarrow$}
& \multicolumn{3}{c}{\textbf{DockQ} $\bm \uparrow$} \\
\cmidrule(lr){3-5} \cmidrule(lr){6-8} \cmidrule(lr){9-11}
\textbf{Dataset} & \textbf{Method}
& Mean & Median & Std
& Mean & Median & Std
& Mean & Median & Std \\
\midrule
\multirow{2}{*}{DIPS-Het}
& ESM-2-650M      & 8.34 & 6.92 & 6.60 & 9.08 & 6.78 & 7.30 & 0.24 & 0.13 & 0.25 \\
& E1-600M (ours) & 8.17 & 5.94 & 7.29 & 8.95 & 6.68 & 7.71 & 0.27 & 0.16 & 0.28 \\
\midrule
\multirow{2}{*}{DB5.5}
& ESM-2-650M      & 12.77 & 12.72 & 5.55 & 12.12 & 12.00 & 4.37 & 0.08 & 0.04 & 0.11 \\
& E1-600M (ours) & 11.46 & 11.52 & 4.98 & 11.40 & 10.74 & 5.15 & 0.09 & 0.05 & 0.10 \\
\bottomrule
\end{tabular}
\end{table}

In \Cref{tab:plm-sensitivity}, we compare the performance of \textsc{GuideDock} when using ESM-2-650M~\citep{lin2023esm2} versus E1-600M~\citep{jain2025e1} embeddings for protein sequence representation. In these experiments, switching from E1-600M to ESM-2-650M yields only modest changes across metrics, suggesting that the gains of \textsc{GuideDock} are not solely attributable to the choice of protein language model. The performance difference may be more pronounced with smaller PLMs, which we leave to future work.

\section{Selective Two-Stage Docking}
\label[appendix]{appendix:efficiency-study}
To examine the potential efficiency gain in a high-throughput setting, we evaluated a two-stage workflow on the 206 usable DIPS-Het examples. A first-stage method predicts a pose for every pair; its highest-scoring predictions are accepted directly, and full-search HDOCK handles the remaining pairs. \textsc{GuideDock} predictions are ranked by agreement between the generated distance map and predicted pose, while EBMDock predictions are ranked by lowest energy. HDOCK alone produces 191/206 acceptable-or-better poses, using DockQ $\geq 0.23$ as the threshold.

\begin{table}[ht]
\centering
\caption{Selective first-stage docking followed by HDOCK on DIPS-Het. Time savings are estimated relative to HDOCK alone for the \textsc{GuideDock} workflow.}
\label{tab:selective-docking}
\small
\setlength{\tabcolsep}{4pt}
\begin{tabular}{lccccc}
\toprule
First-stage & \multicolumn{2}{c}{Acceptable or better} & \multicolumn{2}{c}{Mean DockQ} & Time \\
\cmidrule(lr){2-3}\cmidrule(lr){4-5}
acceptance & GuideDock & EBMDock & GuideDock & EBMDock & saved \\
\midrule
10\% & 191/206 & 189/206 & 0.87 & 0.86 & 6.7\% \\
20\% & 192/206 & 183/206 & 0.83 & 0.80 & 13.9\% \\
50\% & 169/206 & 148/206 & 0.64 & 0.60 & 37.7\% \\
\bottomrule
\end{tabular}
\end{table}

The estimated sequential time savings in \Cref{tab:selective-docking} use the RTX 3090 \textsc{GuideDock} sampling time of 5 seconds per case, add 5.25 seconds per case for confidence scoring, and include the measured HDOCK time for the remaining cases. At 20\% acceptance, the workflow avoids 42 HDOCK calls, retains 189 of the 191 HDOCK-successful cases, and recovers three additional cases, giving 192/206 successes and an estimated 13.9\% time saving. Accepting 50\% yields larger estimated savings but reduces the number of acceptable poses to 169/206. These results illustrate the accuracy-cost tradeoff under the evaluated benchmark conditions.

\section{Example Complexes}
\label[appendix]{appendix:examples}

This section provides additional visualizations of generated complexes compared with other MSA-free deep learning baselines. DIPS-Het complex IDs follow the convention \texttt{\{PDB code\}-\{binder chain\}-\{receptor chains\}}.

\begin{figure}
\centering
\setlength{\tabcolsep}{6pt}

\begin{tabular}{>{\centering\arraybackslash}m{0.1\linewidth} c c c c}
    & Ground Truth & \textsc{GuideDock} & EBMDock & ElliDock \\ \hline
    & \\
    \textbf{2SIC} &

    \begin{subfigure}[c]{0.2\linewidth}
        \centering
        \includegraphics[height=2.0cm]{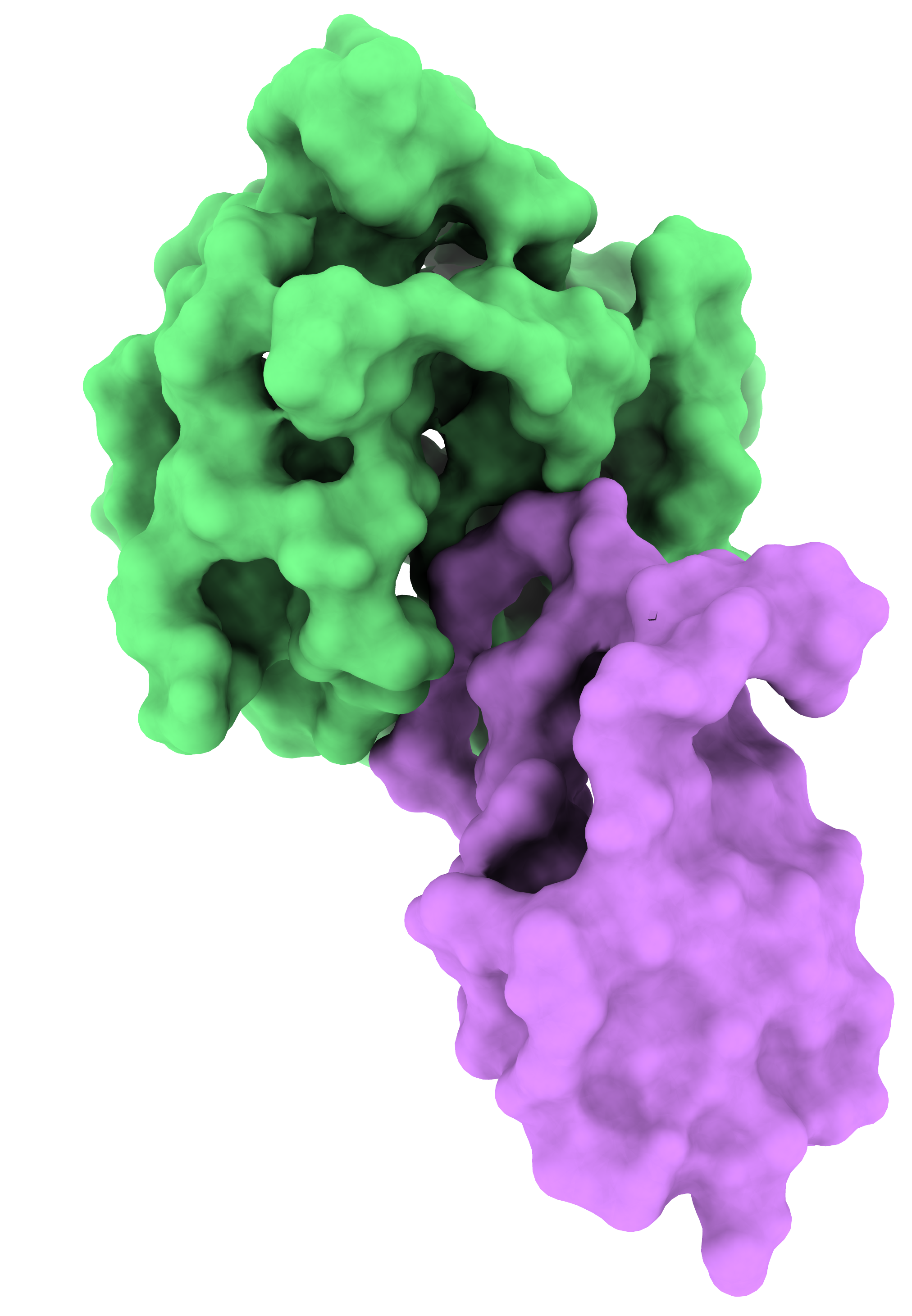}
        \caption*{DockQ = 1.00}
    \end{subfigure} &

    \begin{subfigure}[c]{0.2\linewidth}
        \centering
        \includegraphics[height=2.0cm]{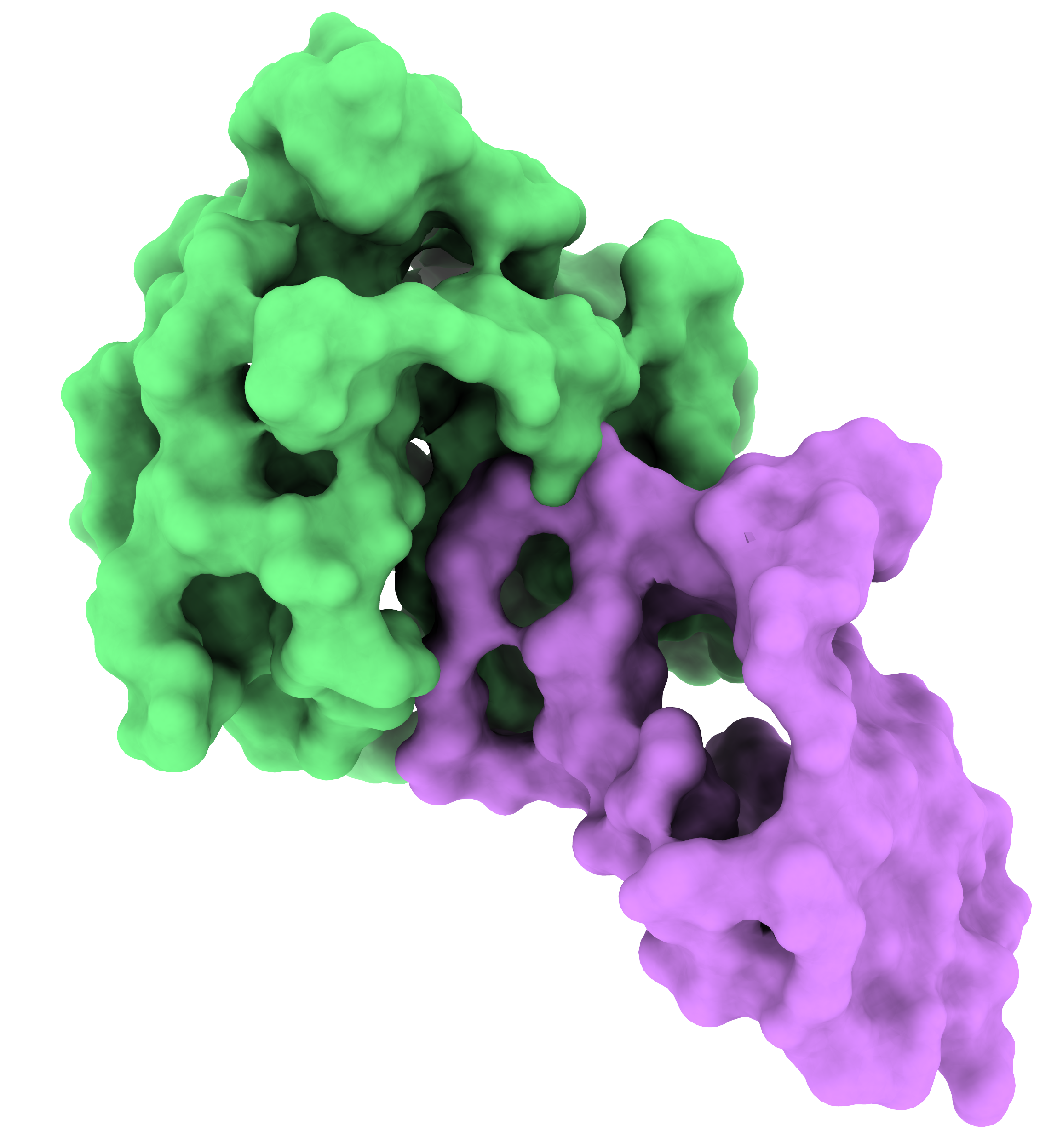}
        \caption*{DockQ = 0.51}
    \end{subfigure} &

    \begin{subfigure}[c]{0.18\linewidth}
        \centering
        \includegraphics[height=2.0cm]{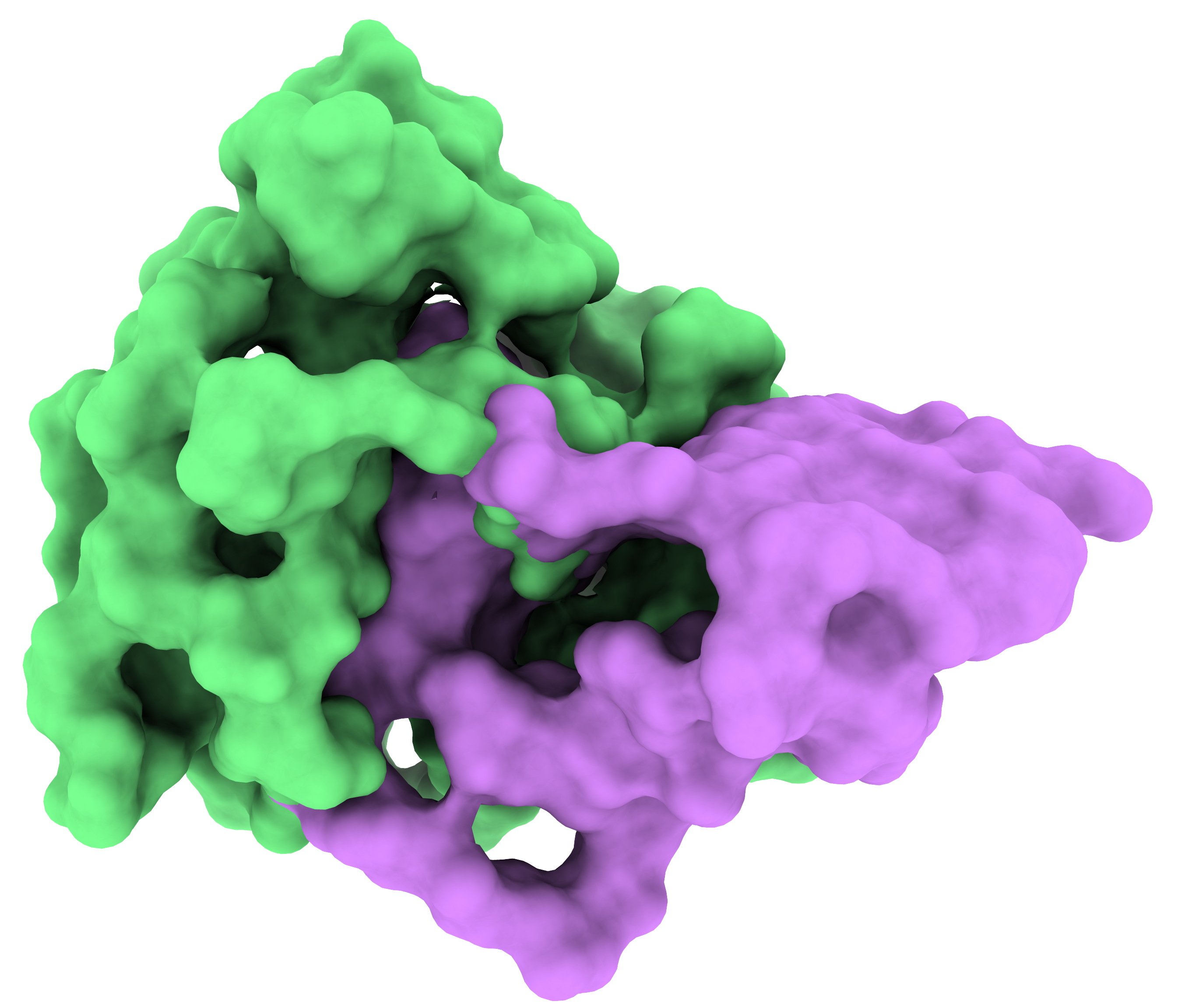}
        \caption*{DockQ = 0.07}
    \end{subfigure} &

    \begin{subfigure}[c]{0.2\linewidth}
        \centering
        \includegraphics[height=2.0cm]{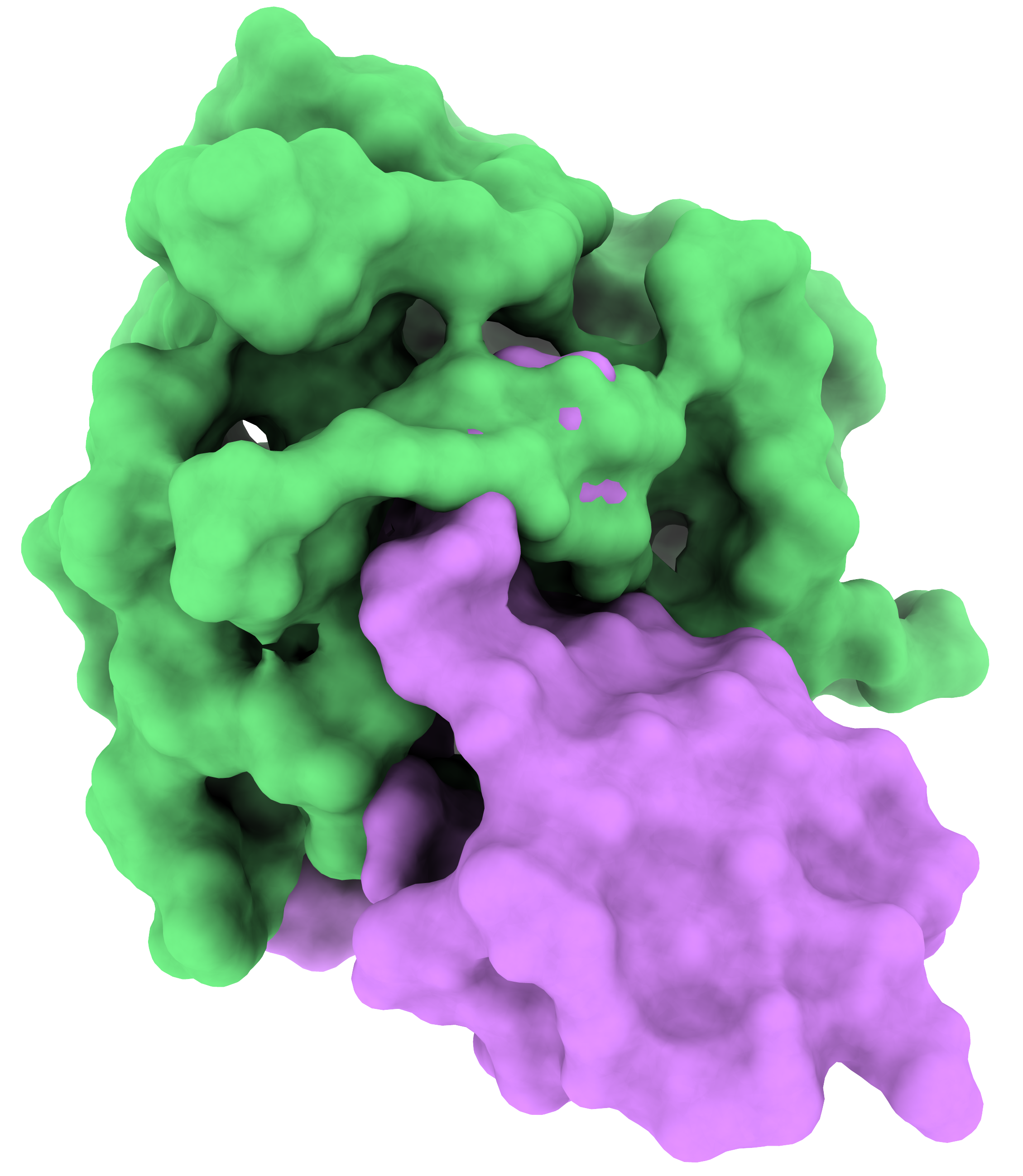}
        \caption*{DockQ = 0.14}
    \end{subfigure} \\
    \\
    \textbf{1IRA} &

    \begin{subfigure}[c]{0.15\linewidth}
        \centering
        \includegraphics[height=1.4cm]{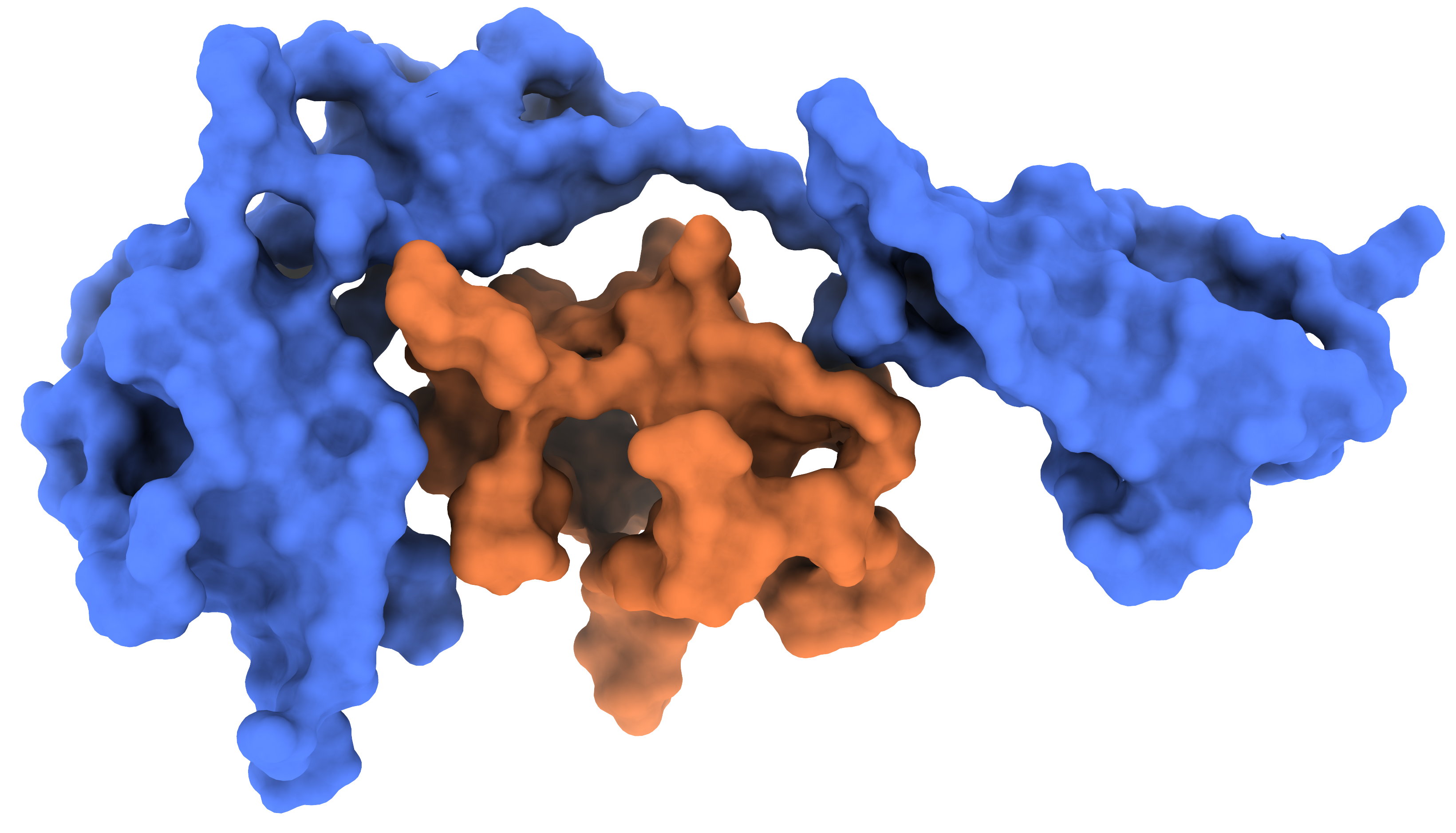}
        \caption*{DockQ = 1.00}
    \end{subfigure} &

    \begin{subfigure}[c]{0.15\linewidth}
        \centering
        \includegraphics[height=1.4cm]{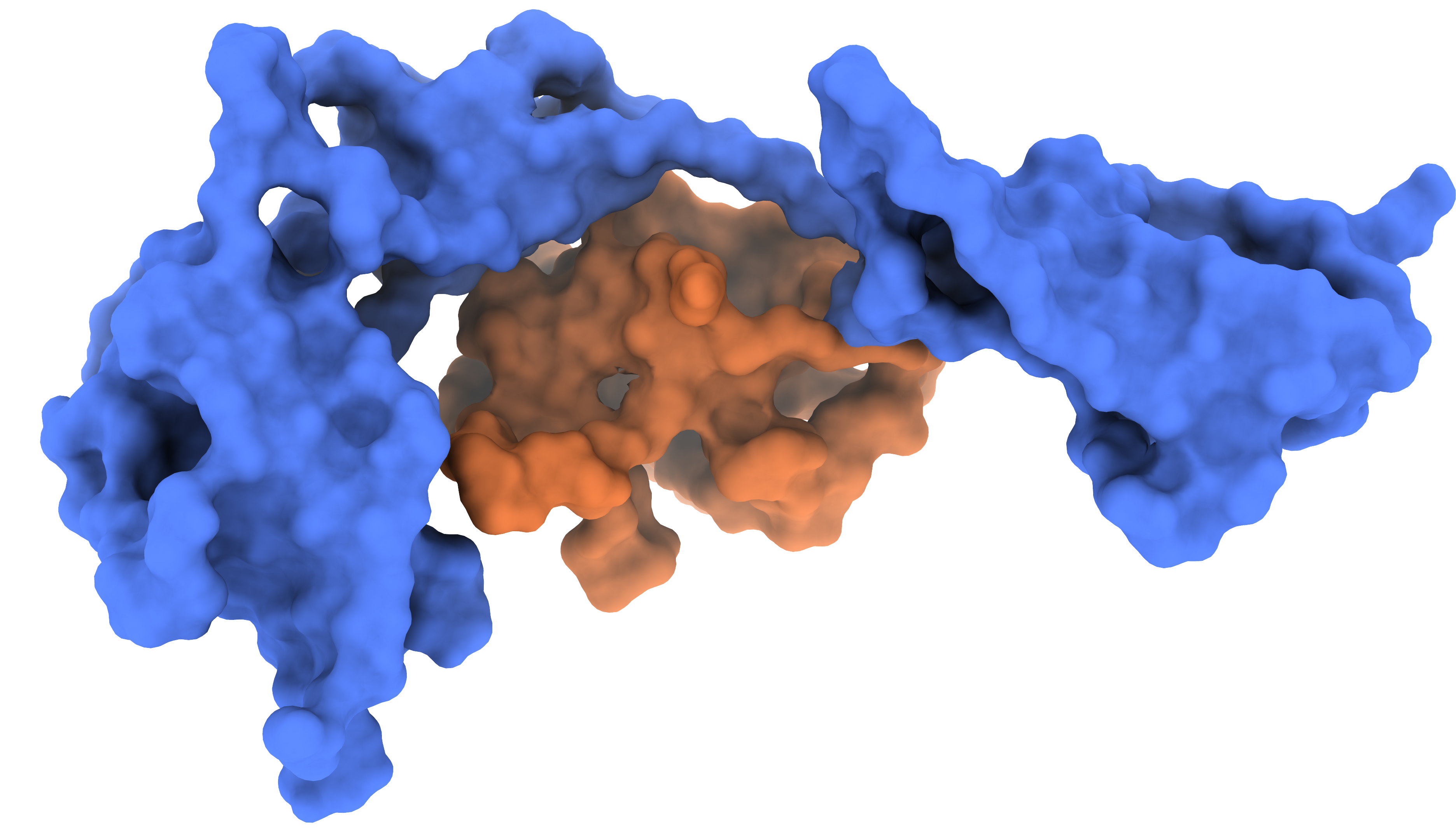}
        \caption*{DockQ = 0.14}
    \end{subfigure} &

    \begin{subfigure}[c]{0.15\linewidth}
        \centering
        \includegraphics[height=1.4cm]{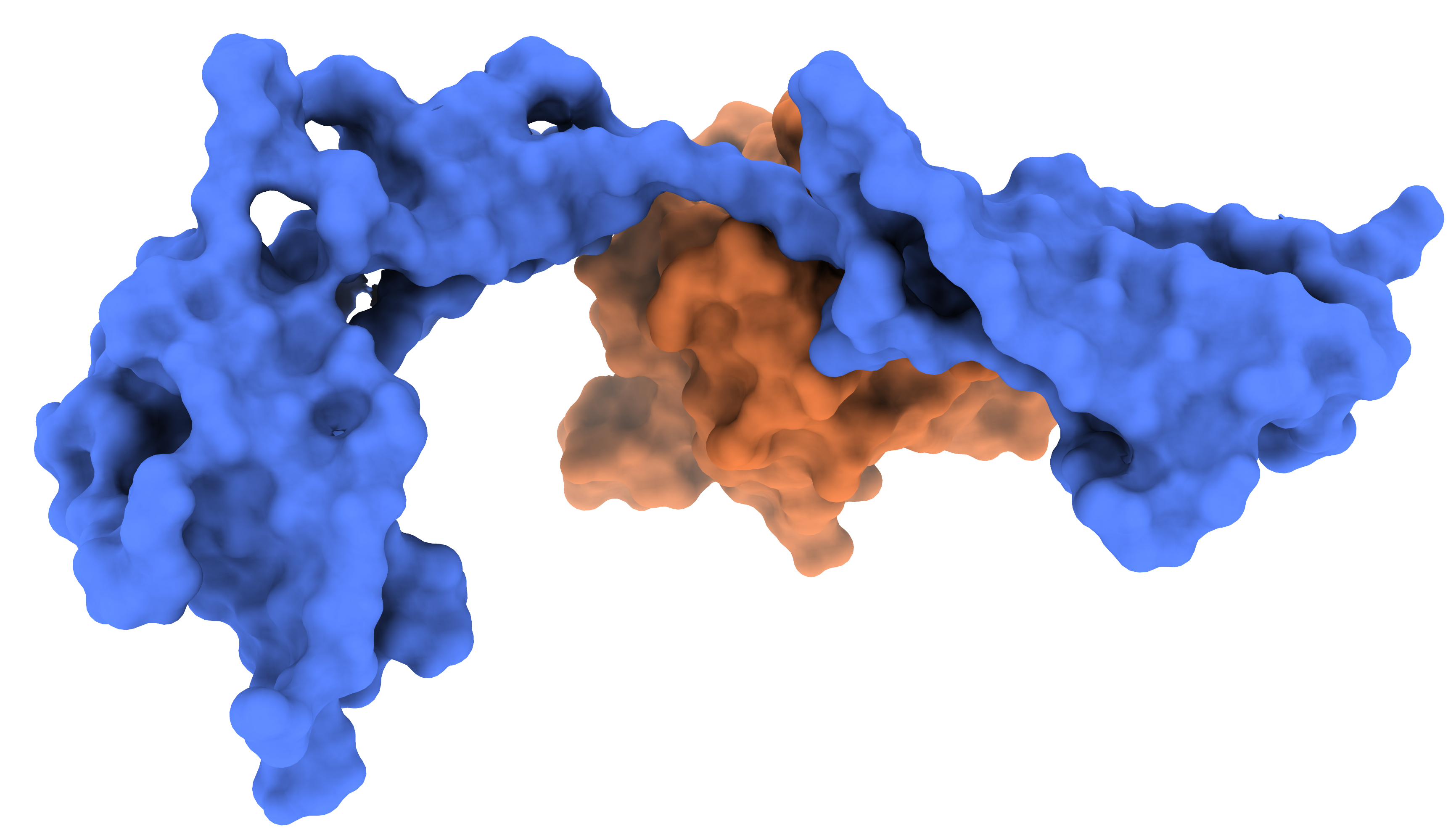}
        \caption*{DockQ = 0.023}
    \end{subfigure} &

    \begin{subfigure}[c]{0.15\linewidth}
        \centering
        \includegraphics[height=1.4cm]{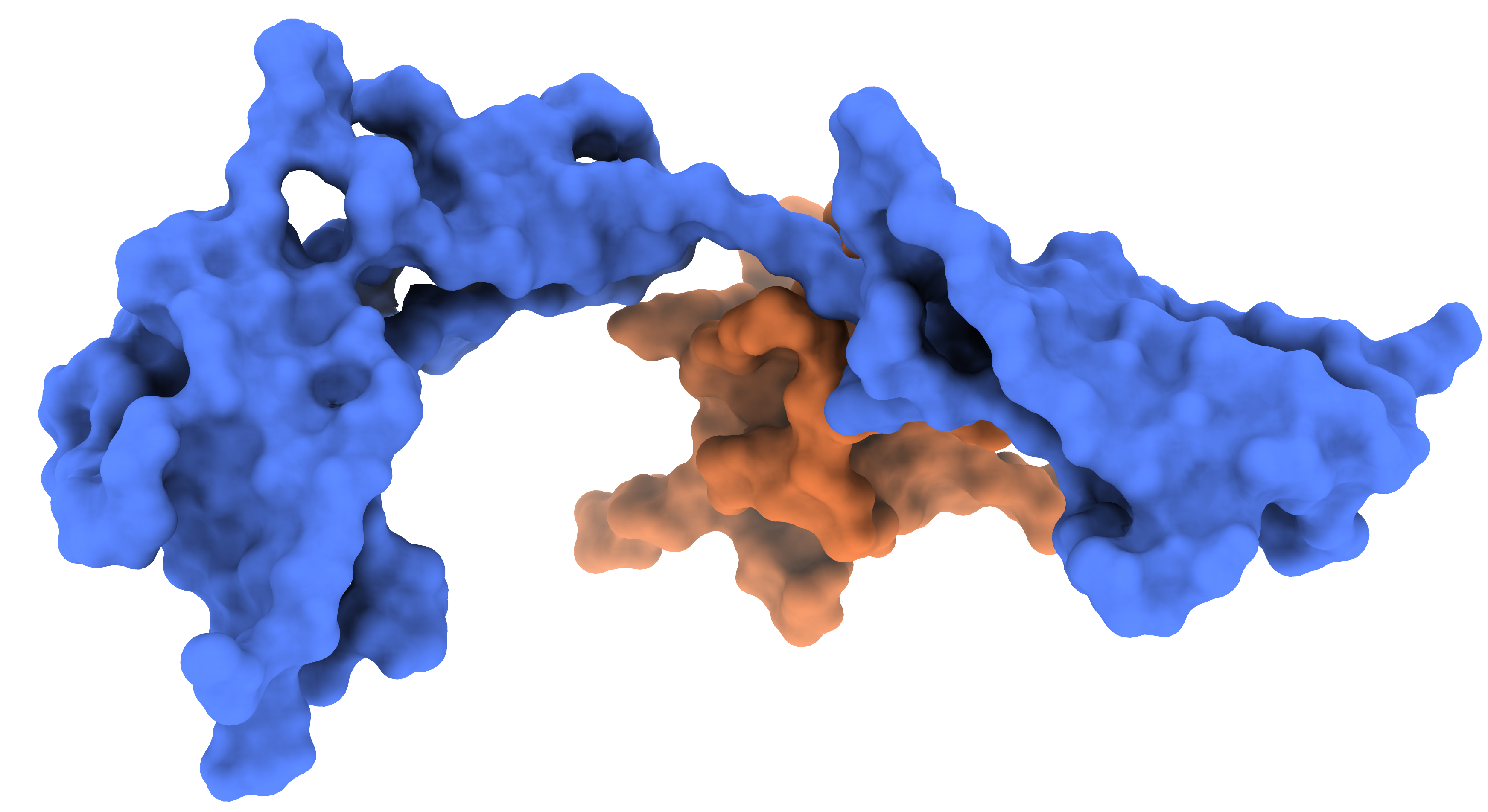}
        \caption*{DockQ = 0.097}
    \end{subfigure} \\

    \\

    \textbf{4HRT-D-ABC} &

    \begin{subfigure}[c]{0.18\linewidth}
        \centering
        \includegraphics[height=1.6cm]{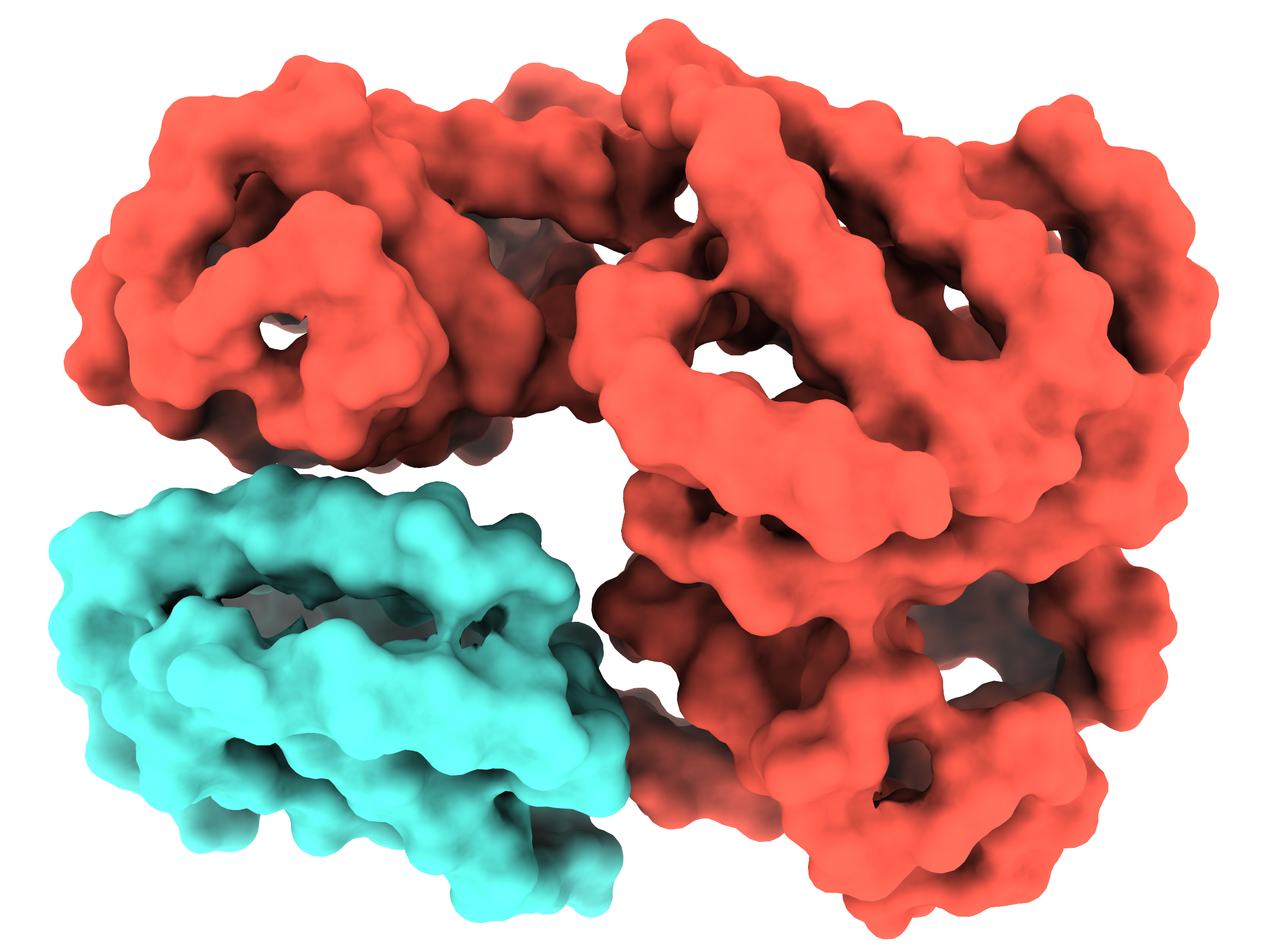}
        \caption*{DockQ = 1.00}
    \end{subfigure} &

    \begin{subfigure}[c]{0.18\linewidth}
        \centering
        \includegraphics[height=1.6cm]{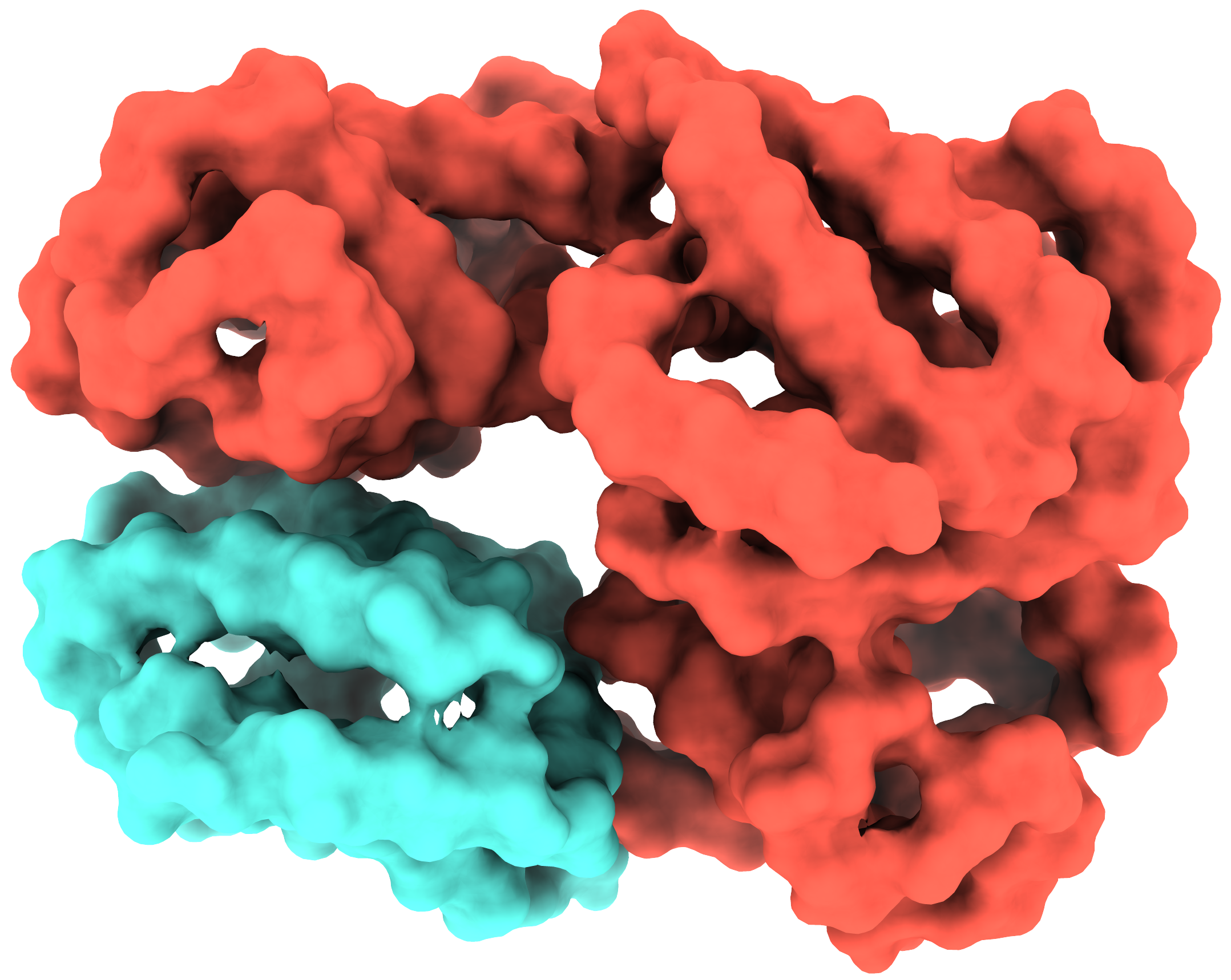}
        \caption*{DockQ = 0.71}
    \end{subfigure} &

    \begin{subfigure}[c]{0.18\linewidth}
        \centering
        \includegraphics[height=1.6cm]{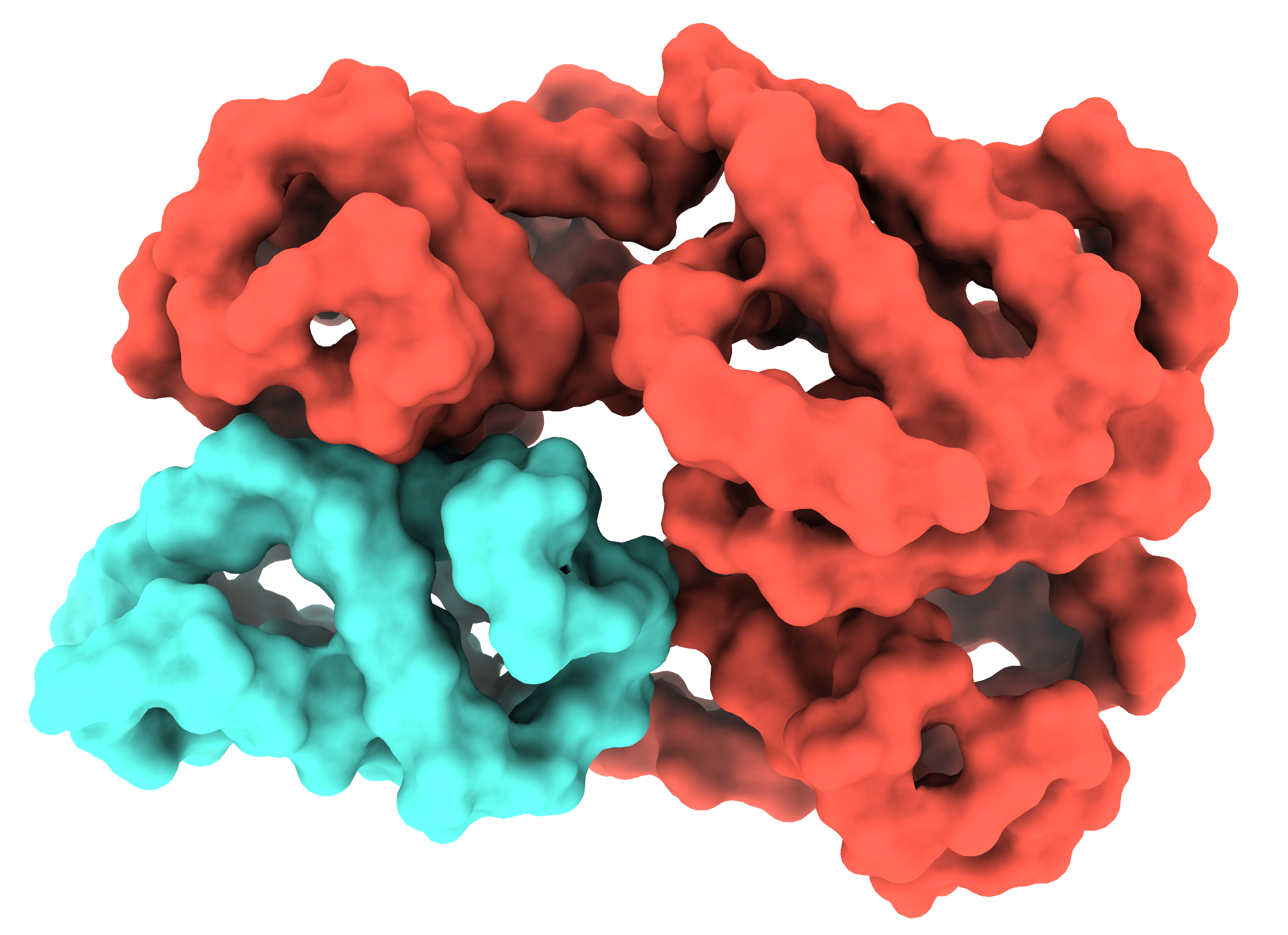}
        \caption*{DockQ = 0.048}
    \end{subfigure} &

    \begin{subfigure}[c]{0.18\linewidth}
        \centering
        \includegraphics[height=1.6cm]{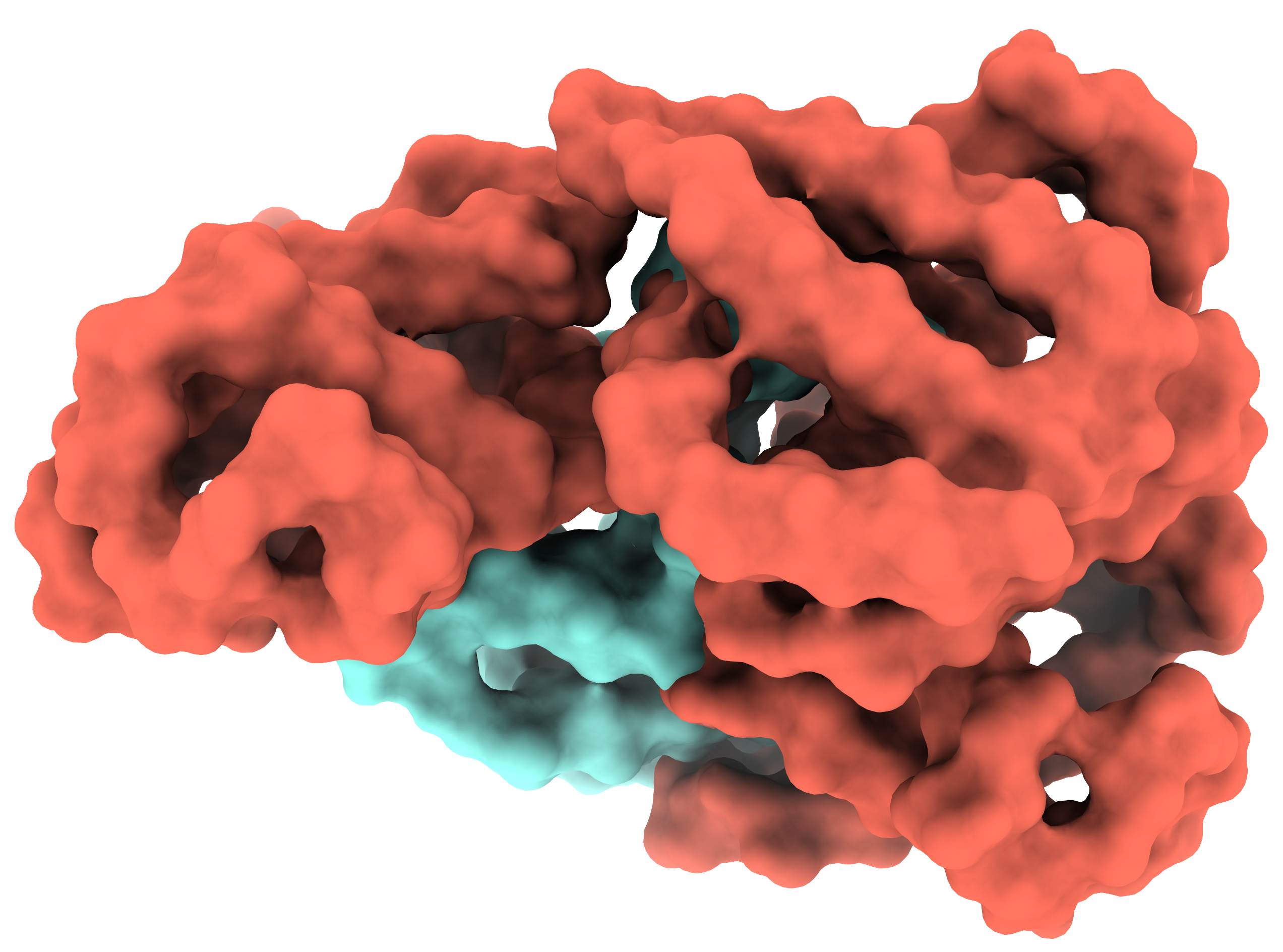}
        \caption*{DockQ = 0.020}
    \end{subfigure} \\

        \\

    \textbf{5YRH-A-B} &

    \begin{subfigure}[c]{0.18\linewidth}
        \centering
        \includegraphics[height=1.6cm]{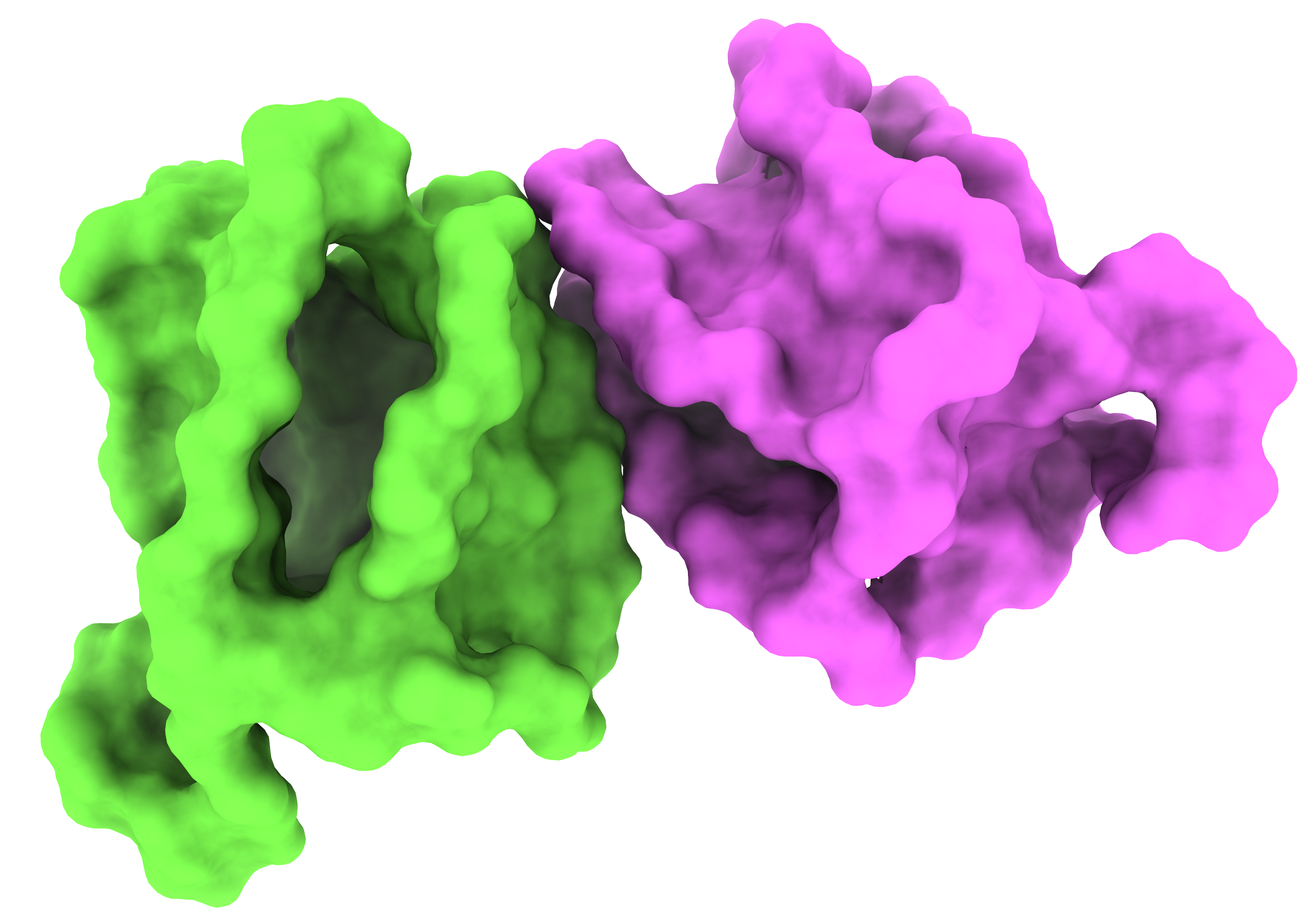}
        \caption*{DockQ = 1.00}
    \end{subfigure} &

    \begin{subfigure}[c]{0.18\linewidth}
        \centering
        \includegraphics[height=1.6cm]{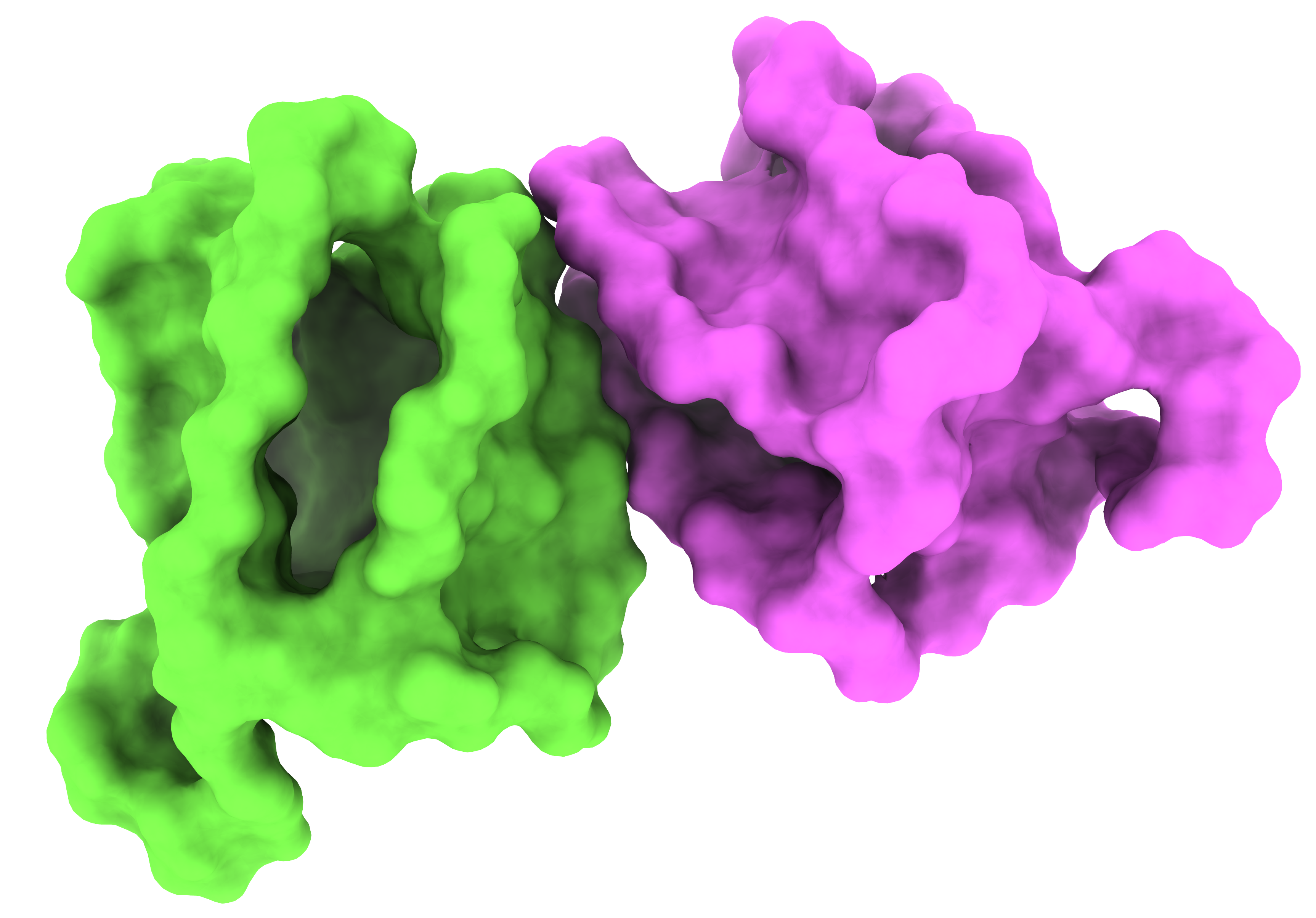}
        \caption*{DockQ = 0.70}
    \end{subfigure} &

    \begin{subfigure}[c]{0.18\linewidth}
        \centering
        \includegraphics[height=1.6cm]{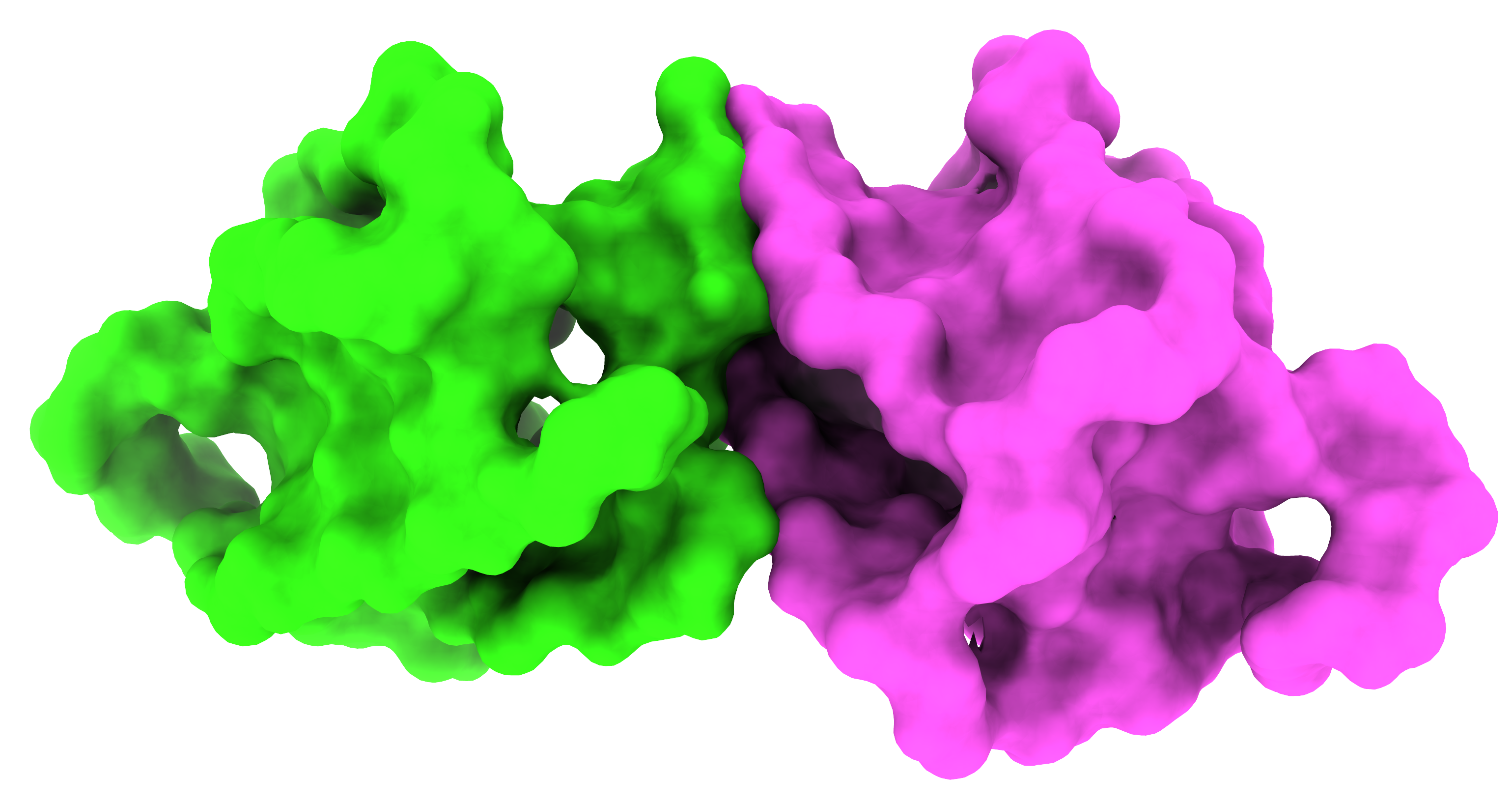}
        \caption*{DockQ = 0.23}
    \end{subfigure} &

    \begin{subfigure}[c]{0.18\linewidth}
        \centering
        \includegraphics[height=1.6cm]{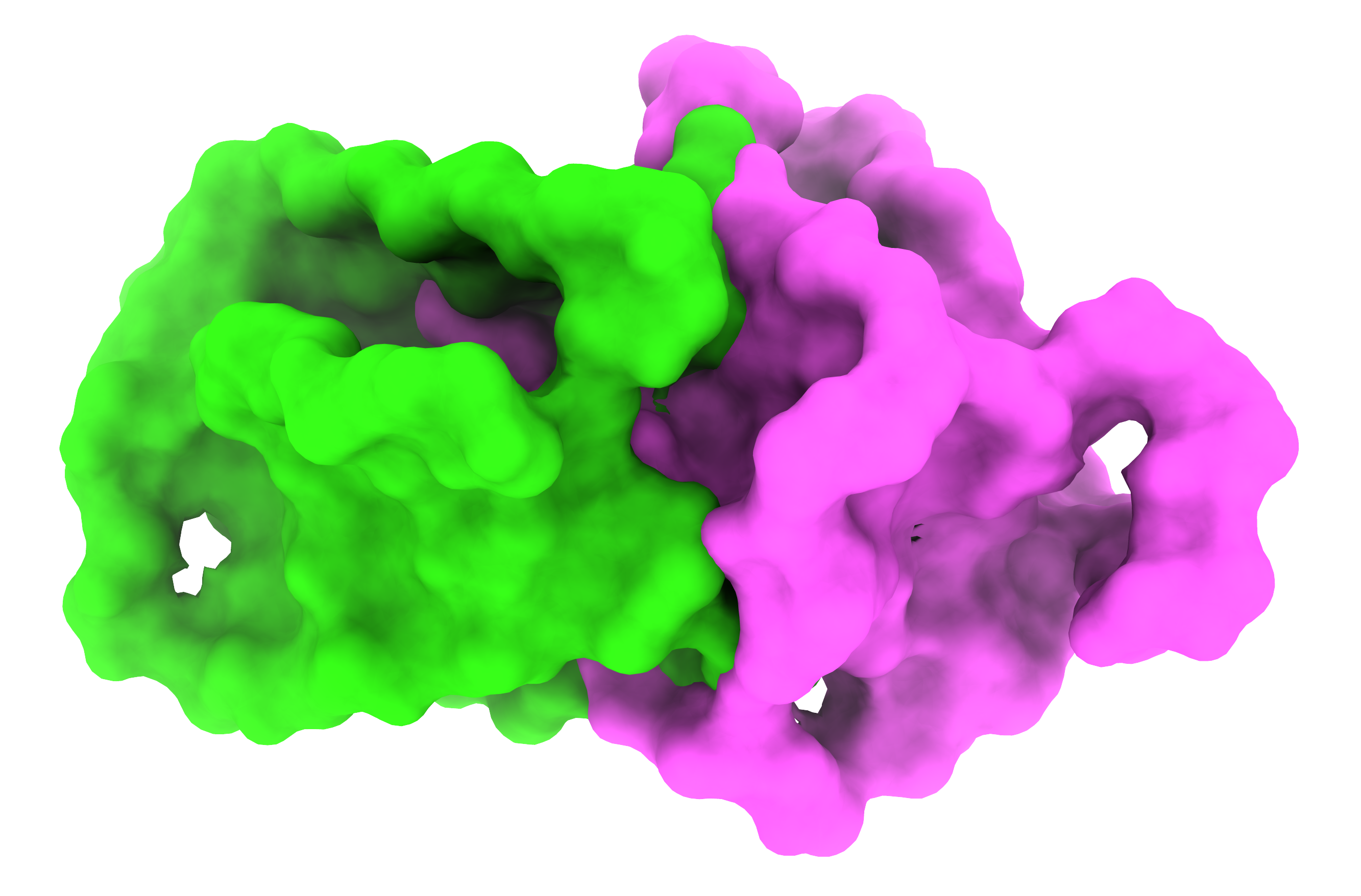}
        \caption*{DockQ = 0.060}
    \end{subfigure} \\
\end{tabular}

\caption{Example complexes generated by \textsc{GuideDock} compared to common MSA-free baselines. Each row corresponds to a complex, and each column corresponds to a method.}
\label{fig:example_complexes}
\end{figure}

\section{{DIPS-Het Chain-Pair Identifiers}}
\label[appendix]{appendix:recovered-dips-ids}
{The following 206 identifiers are from the recovered evaluation archive. Each identifier is formatted as PDB code, binder chain or chains, and receptor chain or chains, separated by underscores.}

{\footnotesize
\begin{center}
\begin{tabular}{llll}
\texttt{1M57\_D\_ABC} & \texttt{5JKC\_A\_B} & \texttt{7NNL\_D\_ABC} & \texttt{4OYD\_A\_B} \\
\texttt{7RNW\_B\_AYZ} & \texttt{6GZC\_D\_ABC} & \texttt{4EEC\_A\_BC} & \texttt{5H67\_C\_AB} \\
\texttt{5A63\_C\_ABD} & \texttt{6FTO\_C\_AB} & \texttt{5JH5\_D\_ABC} & \texttt{6C0Y\_I\_AEM} \\
\texttt{7ATE\_B\_ACD} & \texttt{7CNR\_D\_ABC} & \texttt{4HRT\_D\_ABC} & \texttt{4XSS\_F\_BE} \\
\texttt{5H67\_B\_AC} & \texttt{5JH5\_B\_ACD} & \texttt{7F5M\_B\_AC} & \texttt{3ZV0\_B\_ACD} \\
\texttt{7SZ0\_A\_BCD} & \texttt{5M5E\_C\_BD} & \texttt{7RNW\_Z\_ABY} & \texttt{4EEC\_B\_AC} \\
\texttt{6R17\_D\_ABC} & \texttt{6C0Y\_E\_AIM} & \texttt{3A5Z\_D\_ABC} & \texttt{6J4O\_A\_B} \\
\texttt{5DOB\_A\_B} & \texttt{7ATE\_D\_ABC} & \texttt{5HQP\_D\_ABC} & \texttt{2A4R\_C\_ABD} \\
\texttt{5VLL\_Z\_AY} & \texttt{1JLT\_A\_B} & \texttt{3SXU\_B\_AC} & \texttt{6GZC\_A\_BCD} \\
\texttt{6GZC\_C\_ABD} & \texttt{2FBW\_D\_ABC} & \texttt{5D7G\_D\_ABC} & \texttt{4DFC\_A\_B} \\
\texttt{6FTO\_A\_BC} & \texttt{7QIH\_A\_B} & \texttt{7SZ0\_C\_ABD} & \texttt{4IYP\_A\_C} \\
\texttt{6R17\_B\_ACD} & \texttt{6KMQ\_A\_B} & \texttt{6FTO\_B\_AC} & \texttt{3MEU\_B\_ACD} \\
\texttt{5QZU\_A\_B} & \texttt{7SZ0\_B\_ACD} & \texttt{7F5M\_C\_AB} & \texttt{2P1O\_A\_BC} \\
\texttt{1M57\_B\_ACD} & \texttt{3SXU\_A\_BC} & \texttt{5D7G\_C\_ABD} & \texttt{1QOV\_M\_HL} \\
\texttt{7LTS\_D\_ABC} & \texttt{3A5Z\_C\_ABD} & \texttt{2A4R\_A\_BCD} & \texttt{7U7N\_C\_ABD} \\
\texttt{2DSP\_B\_I} & \texttt{3C5W\_P\_AC} & \texttt{4UE6\_B\_R} & \texttt{3G5O\_C\_ABD} \\
\texttt{1TY4\_A\_BCD} & \texttt{3ZV0\_A\_BCD} & \texttt{3G5O\_D\_ABC} & \texttt{7NNL\_A\_BCD} \\
\texttt{4Y5O\_A\_B} & \texttt{5VLL\_Y\_AZ} & \texttt{5CK3\_A\_B} & \texttt{4HRT\_C\_ABD} \\
\texttt{7U7N\_A\_BCD} & \texttt{2FBW\_C\_ABD} & \texttt{4QLB\_E\_ACG} & \texttt{4OZ1\_A\_BC} \\
\texttt{2A4R\_D\_ABC} & \texttt{3MEU\_A\_BCD} & \texttt{6GZC\_B\_ACD} & \texttt{5M5E\_B\_CD} \\
\texttt{7ATE\_C\_ABD} & \texttt{5HQP\_A\_BCD} & \texttt{3A5Z\_B\_ACD} & \texttt{4I5N\_B\_AC} \\
\texttt{3OJY\_C\_AB} & \texttt{6B1U\_E\_AB} & \texttt{1TY4\_D\_ABC} & \texttt{1YRT\_A\_B} \\
\texttt{3L4Q\_A\_C} & \texttt{2F8V\_T\_AB} & \texttt{4QLB\_C\_AEG} & \texttt{7MU2\_A\_B} \\
\texttt{6R17\_A\_BCD} & \texttt{7LTS\_C\_ABD} & \texttt{7U7N\_D\_ABC} & \texttt{7ATE\_A\_BCD} \\
\texttt{4Y61\_A\_B} & \texttt{1E1H\_D\_ABC} & \texttt{4QLB\_A\_CEG} & \texttt{4XSS\_B\_EF} \\
\texttt{3BPQ\_D\_ABC} & \texttt{1TY4\_C\_ABD} & \texttt{3C5W\_C\_AP} & \texttt{3OJY\_A\_BC} \\
\end{tabular}
\end{center}
\begin{center}
\begin{tabular}{llll}
\texttt{7KM6\_H\_L} & \texttt{2A4R\_B\_ACD} & \texttt{3G5O\_A\_BCD} & \texttt{7CNR\_C\_ABD} \\
\texttt{5A63\_B\_ACD} & \texttt{3BPQ\_C\_ABD} & \texttt{6NVW\_A\_B} & \texttt{5M5E\_D\_BC} \\
\texttt{5ZWB\_A\_B} & \texttt{7U7N\_B\_ACD} & \texttt{2F8V\_A\_BT} & \texttt{7LTS\_A\_BCD} \\
\texttt{3BPQ\_A\_BCD} & \texttt{2FBW\_B\_ACD} & \texttt{3SND\_A\_BCD} & \texttt{5KY7\_A\_B} \\
\texttt{3C5W\_A\_CP} & \texttt{6FC1\_A\_B} & \texttt{7RNW\_A\_BYZ} & \texttt{4LN0\_B\_AC} \\
\texttt{4XSS\_E\_BF} & \texttt{6C0Y\_A\_EIM} & \texttt{4HRT\_B\_ACD} & \texttt{2FBW\_A\_BCD} \\
\texttt{5MR3\_C\_ABD} & \texttt{5MR3\_B\_ACD} & \texttt{4ZXS\_A\_B} & \texttt{1QOV\_L\_HM} \\
\texttt{2V4I\_D\_ABC} & \texttt{1M57\_A\_BCD} & \texttt{6CWX\_A\_B} & \texttt{7SZ0\_D\_ABC} \\
\texttt{5A63\_D\_ABC} & \texttt{1LPH\_A\_B} & \texttt{6B1U\_A\_BE} & \texttt{6B1U\_B\_AE} \\
\texttt{2D5R\_A\_B} & \texttt{2HHF\_A\_B} & \texttt{5VLL\_A\_YZ} & \texttt{3ZV0\_D\_ABC} \\
\texttt{7NNL\_C\_ABD} & \texttt{7N1N\_A\_B} & \texttt{4J2L\_A\_C} & \texttt{3G5O\_B\_ACD} \\
\texttt{2V4I\_C\_ABD} & \texttt{7F5M\_A\_BC} & \texttt{5ME5\_A\_B} & \texttt{5IC6\_B\_AE} \\
\texttt{1EGP\_A\_B} & \texttt{2V4I\_A\_BCD} & \texttt{1TY4\_B\_ACD} & \texttt{5HQP\_C\_ABD} \\
\texttt{3BPQ\_B\_ACD} & \texttt{5D7G\_A\_BCD} & \texttt{5YRH\_A\_B} & \texttt{4I5N\_A\_BC} \\
\texttt{3SND\_B\_ACD} & \texttt{4LN0\_C\_AB} & \texttt{6U07\_A\_B} & \texttt{4H62\_K\_QV} \\
\texttt{5MR3\_A\_BCD} & \texttt{4H62\_V\_KQ} & \texttt{5ZWL\_E\_G} & \texttt{2F8V\_B\_AT} \\
\texttt{3A5Z\_A\_BCD} & \texttt{2P1O\_B\_AC} & \texttt{2P1O\_C\_AB} & \texttt{7ZVY\_A\_G} \\
\texttt{5IC6\_A\_BE} & \texttt{1E1H\_B\_ACD} & \texttt{4I5N\_C\_AB} & \texttt{4OZ1\_B\_AC} \\
\texttt{6ZDX\_A\_B} & \texttt{4QLB\_G\_ACE} & \texttt{1M57\_C\_ABD} & \texttt{4LN0\_A\_BC} \\
\texttt{2V4I\_B\_ACD} & \texttt{5JH5\_A\_BCD} & \texttt{7LTS\_B\_ACD} & \texttt{7NNL\_B\_ACD} \\
\texttt{4H62\_Q\_KV} & \texttt{5D7G\_B\_ACD} & \texttt{6R17\_C\_ABD} & \texttt{5H67\_A\_BC} \\
\texttt{1E1H\_C\_ABD} & \texttt{1MU2\_A\_B} & \texttt{4OZ1\_C\_AB} & \texttt{1E1H\_A\_BCD} \\
\texttt{4HRT\_A\_BCD} & \texttt{5HQP\_B\_ACD} & \texttt{5A63\_A\_BCD} & \texttt{5BRK\_A\_B} \\
\texttt{3OJY\_B\_AC} & \texttt{1JEQ\_A\_B} & \texttt{5JH5\_C\_ABD} & \texttt{7CNR\_B\_ACD} \\
\texttt{7VKB\_A\_B} & \texttt{7CNR\_A\_BCD} & \texttt{3ZV0\_C\_ABD} & \texttt{1QOV\_H\_LM} \\
\texttt{5MR3\_D\_ABC} & \texttt{5W3X\_A\_B} &  &  \\
\end{tabular}
\end{center}
}
\end{document}